\documentclass{article}

\usepackage{microtype}
\usepackage{graphicx}
\usepackage{subcaption}
\usepackage{booktabs}
\usepackage[table]{xcolor}
\usepackage{multirow}
\usepackage{amsmath}
\usepackage{amssymb}
\usepackage{mathtools}
\usepackage{amsthm}

\usepackage[preprint]{icml2027}
\usepackage{placeins}
\usepackage[hyperfootnotes=false]{hyperref}
\usepackage[capitalize,noabbrev]{cleveref}

\newcommand{\ours}{FMPI}
\definecolor{algogreen}{HTML}{DFF0E2}

\theoremstyle{plain}
\newtheorem{theorem}{Theorem}[section]
\newtheorem{proposition}[theorem]{Proposition}
\newtheorem{lemma}[theorem]{Lemma}

\theoremstyle{definition}

\theoremstyle{remark}

\graphicspath{{picture/}}

\icmltitlerunning{Flow Map Credit Assignment for Diffusion RL}

\begin{document}

\twocolumn[
  \icmltitle{Flow Map Credit Assignment for Diffusion Reinforcement Learning}

  \icmlsetsymbol{corr}{$\dagger$}
  \begin{icmlauthorlist}
    \icmlauthor{Ke Hu}{kling}
    \icmlauthor{Lingxiao Yang}{kling}
    \icmlauthor{Chengru Song}{kling}
    \icmlauthor{Peiqin Sun}{kling,corr}
  \end{icmlauthorlist}
  \icmlaffiliation{kling}{KlingAI Research}
  \icmlcorrespondingauthor{Peiqin Sun}{speiqin@gmail.com}
  \icmlkeywords{diffusion models, reinforcement learning, credit assignment, flow matching}
  \vskip 0.3in
]

\printAffiliationsAndNotice{}

\begin{abstract}
Online reinforcement learning aligns diffusion and flow models to terminal rewards, but accurate step-level credit assignment remains noisy and costly. We argue that step-level credit assignment should exploit the generative model's own trajectory structure, rather than relying on expensive trajectory groups. 
We propose \textbf{Flow Map Policy Iteration (FMPI)}, an online framework that uses a flow map as a critic for diffusion alignment. By mapping any noisy state directly to its clean deterministic endpoint, a flow map satisfies the Bellman equation under terminal rewards and reduces policy evaluation to flow map distillation. This critic enables zeroth-order policy improvement via reverse-SDE perturbations, yielding standard policy gradients with step credit without prompt groups or value models. 
Our experiments show that FMPI converges faster, achieves stronger alignment than existing baselines, and jointly produces an aligned few-step flow map. Our results point toward a unified paradigm where online alignment and few-step distillation directly reinforce each other.
\end{abstract}

\section{Introduction}
\label{sec:introduction}

Diffusion and flow-matching models \citep{ho2020denoising,liu2022flow,albergo2025stochastic,lipman2022flow,song2020score} are the leading generative models for images, video, and other continuous domains. In practice, however, sampling from the pre-training distribution $p_{\mathrm{data}}$ is rarely enough: we seek to steer generation toward human preferences or task objectives specified by terminal rewards $R(x_0, c)$ \citep{xu2023imagereward,uehara2024understanding}.

To optimize terminal rewards, online reinforcement learning uses multi-step denoising as a finite-horizon Markov decision process and applies policy gradients along sampling trajectories \citep{black2024training,fan2023dpok,xue2025dancegrpo,liu2026flow}. 
Yet methods such as Flow-GRPO \citep{liu2026flow} and DanceGRPO \citep{xue2025dancegrpo} suffer from a fundamental credit assignment bottleneck under terminal rewards. 
They rely on generating a group of trajectories per prompt to estimate a baseline, and then assign the same advantage uniformly to every denoising step. 
This uniform assignment treats all denoising steps as equally responsible for the final image, reinforcing poor steps alongside good ones and making step-level credit inaccurate.
Recent step-level extensions attempt to isolate per-step contributions through trajectory branching or causal interventions \citep{jin2026consis,he2026tempflow}, or estimate stepwise reward gains via Tweedie predictions and multi-step ODE look-aheads \citep{savani2026stepwise}. However, these approaches still incur extral sampling costs or rely on inaccurate high-noise approximations, and they continue to depend on group comparisons to estimate advantages. 
This raises the central question of this work:
\begin{center}
\vspace{-0.4ex}
\parbox{0.94\columnwidth}{\centering\itshape Beyond group-based comparisons, can we achieve more accurate step-level credit assignment in diffusion RL?}
\vspace{-0.4ex}
\end{center}

In classical reinforcement learning, step-level credit assignment beyond group comparisons is naturally achieved by actor--critic methods, which evaluate actions with a value critic and update the policy using its directional guidance \citep{silver2014deterministic,lillicrap2015continuous}. 
In diffusion and flow models, however, training a value critic directly on high-dimensional noisy states under sparse terminal rewards is difficult, and hard to keep calibrated as the policy improves. 

\begin{figure*}[!t]
  \centering
  \includegraphics[width=\textwidth,trim=44.5bp 106.5bp 16.0bp 90.5bp,clip]{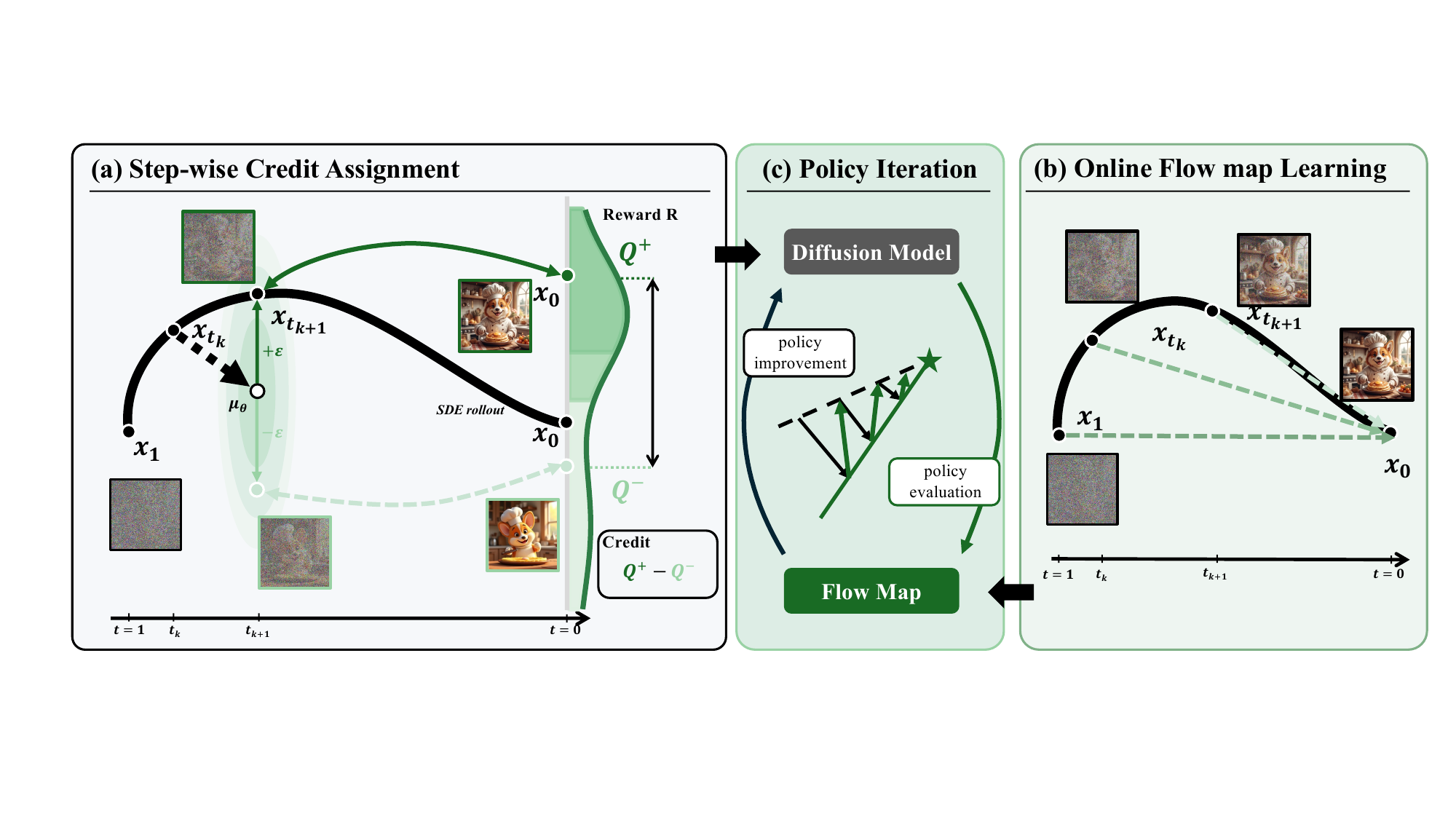}
  \vspace{-1.4ex}
  \caption{Overview of flow map Policy Iteration (FMPI). \textbf{(a)} Symmetric Gaussian probes around $\mu_\theta$ jump to clean endpoints via the flow map, yielding a zero-mean step-wise credit $Q^+ - Q^-$ without backpropagation. \textbf{(b)} Online flow map learning maps intermediate states along the live PF-ODE directly to clean endpoints $x_0$. \textbf{(c)} Policy improvement and policy evaluation alternate in a closed policy-iteration loop.}
  \label{fig:method-overview}
\end{figure*}

To overcome this problem, we propose \textbf{\emph{flow map Policy Iteration (FMPI)}} as in \cref{fig:method-overview}. We leverage flow maps \citep{song2023consistency,lu2025simplifying,boffi2024flow,sabour2026align} to jump directly from noisy states to their PF-ODE clean endpoints.
Under terminal rewards, the value of a noisy state is simply the reward of its endpoint.
Pairing this flow map with any terminal reward directly yields a deterministic critic. 
Because this critic evaluates the deterministic ODE policy, policy improvement naturally calls for Deterministic Policy Gradient (DPG)\citep{silver2014deterministic}. 
However, obtaining analytical action gradients is generally impractical under black-box rewards or expensive backpropagation. 
We therefore adopt Zeroth-Order Deterministic Policy Gradient (ZDPG) \citep{kumar2020zeroth,saglam2024compatible}, estimating action gradients via forward symmetric probes around the policy drift. 
Crucially, we prove that along an SDE rollout, this zeroth-order deterministic gradient reduces directly to a standard stochastic policy gradient. Under this equivalence, the endpoint reward difference serves as an exact, zero-mean step-level credit without backpropagation or prompt groups.

We make the following contributions:
\begin{enumerate}
\vspace{-0.8ex}
\setlength{\itemsep}{1.5pt}
\setlength{\parskip}{0pt}
    \item We introduce \textbf{FMPI}, a new framework for step-level credit assignment in diffusion RL. To our knowledge, FMPI is the first to employ a flow map as an online critic for policy improvement.

    \item We establish a connection between policy evaluation and flow map distillation by showing that, under deterministic denoising, a consistent flow map satisfies the Bellman equation for any terminal reward.

    \item We demonstrate that FMPI achieves faster reward alignment and strong performance and the flow map guides policy improvement while itself evolving into an aligned few-step generator.

\end{enumerate}

\section{Related Work}
\label{sec:related}

\paragraph{Reinforcement Learning for Diffusion Models.}
Post-training RL for diffusion and flow-matching models falls into three main paradigms \citep{uehara2024understanding}.
First, differentiable reward fine-tuning methods---such as ReFL \citep{xu2023imagereward}, AlignProp \citep{prabhudesai2023aligning}, and DRaFT \citep{clark2024directly}, which directly backpropagate reward gradients through the denoising chain. 
However, they require differentiable reward models and suffer from heavy memory overhead and gradient instability over multi-step rollouts.
Second, forward-process reward fine-tuning avoids reverse-SDE likelihoods by optimizing denoising or velocity-regression losses directly on forward latents. Early reward weighted regression \citep{lee2023aligning} reweights standard denoising losses by sample scores, while recent online methods, like DiffusionNFT \citep{zheng2026diffusionnft}, RAM \citep{bergmeister2026reinforce}, and RVM \citep{choi2026scaling}, translate rewards into contrastive or reward weighted velocity targets; DiffusionART \citep{wan2026diffusionart} further stabilizes velocity-space regression via group-aggregated reward tilting and adaptive restoration, removing the unstable forward--reverse consistency force. 
Although solver-agnostic and efficient, these methods rely on terminal scores or group aggregates rather than explicit step-level value critics.
Third, reverse-process policy-gradient RL treats denoising as a finite-horizon MDP to optimize arbitrary teriminal rewards along sampling trajectories. DDPO \citep{black2024training} and DPOK \citep{fan2023dpok} adapt proximal policy updates \citep{schulman2017proximal} to diffusion sampling, and Flow-GRPO \citep{liu2026flow} and DanceGRPO \citep{xue2025dancegrpo} scale this paradigm to flow-matching models via group-relative advantages \citep{shao2024deepseekmath}. Yet these approaches depend on large prompt groups to control variance and still broadcast a single terminal advantage uniformly across all denoising steps. 
FMPI operates in the online reverse-process policy-gradient setting under terminal rewards, but replaces prompt-group comparisons with an online flow map critic for step-level credit assignment.

\paragraph{Credit Assignment for Diffusion Models.}
Standard GRPO-like diffusion algorithms \citep{black2024training,xue2025dancegrpo,liu2026flow} assign a single terminal trajectory advantage uniformly across all denoising steps, conflating early structural decisions with late detail refinements \citep{he2026tempflow,savani2026stepwise,li2026mixgrpo}.
Schedule-level approaches mitigate this mismatch by subsampling SDE steps \citep{xue2025dancegrpo}, confining updates to an ODE--SDE sliding window in MixGRPO \citep{li2026mixgrpo}, reweighting timesteps per reward via discriminability gains in ReCAST \citep{chen2026recast}, or selecting high-noise steps with stronger causal leverage \citep{wan2026supercharging}.
Yet these methods only reshape temporal weights and still broadcast trajectory-level scores rather than evaluating individual step actions.

Finer step-level credit methods follow three directions.
First, SPO \citep{liang2025aesthetic} and LPO \citep{zhang2026diffusion} train step-aware preference or noise-aware latent reward models on noisy states, but remain reward specific and sensitive to online distribution shift.
Second, TempFlow-GRPO \citep{he2026tempflow} and Consis-GCPO \citep{jin2026consis} isolate step contributions via trajectory branching or causal interventions, yet incur heavy rollout overhead and still rely on group comparisons.
Third, look-ahead methods project noisy states to $t = 0$: Stepwise-Flow-GRPO \citep{savani2026stepwise} estimates stepwise reward gains via Tweedie predictions or ODE substeps, trading off high-noise blur against extra denoising cost, whereas flow-map works apply clean look-aheads to test-time steering \citep{sabour2025test,holderrieth2026diamond,huang2026guide} or simulation-free fine-tuning \citep{potaptchik2026meta,mammadov2026wtf} rather than online multi-step RL.
FMPI instead updates a flow map online as a reward-agnostic critic, providing step credit without prompt groups or branching.

\section{Background}
\label{sec:background}

\subsection{Diffusion MDP and Policy Optimization}
\label{sec:bg-mdp-rl}
Given clean data $x_0 \sim p_{\mathrm{data}}$ and Gaussian noise $x_1 \sim \mathcal{N}(0, I_d)$, flow-matching models \citep{lipman2022flow,albergo2025stochastic,liu2026flow},define linear interpolants $x_t = (1 - t)x_0 + t x_1$ for $t \in [0, 1]$ with marginals $p_t$, and train a velocity network $v_\theta(x_t, t, c)$ conditioned on prompt $c \sim p(c)$. 
At test time, samples are generated backward on a grid $1 = t_0 > t_1 > \dots > t_K = 0$ with step sizes $h_k = t_k - t_{k+1} > 0$ by integrating the probability-flow ODE (PF-ODE):
\begin{equation}
\mathrm{d}x_t = v_\theta(x_t, t, c)\,\mathrm{d}t.
\label{eq:pf-ode}
\end{equation}

To optimize $v_\theta$ via reinforcement learning, \citet{black2024training} and \citet{fan2023dpok} cast $K$-step denoising as a finite-horizon MDP. At step $k$, the state is $s_k = (x_{t_k}, t_k, c)$, and the action is the next noisy latent $x_{t_{k+1}} \in \mathbb{R}^d$ drawn from an isotropic Gaussian policy $\pi_\theta(x_{t_{k+1}} \mid s_k) = \mathcal{N}(\mu_\theta(s_k), \sigma_k^2 I_d)$. Transitions are deterministic, $s_{k+1} = (x_{t_{k+1}}, t_{k+1}, c)$, and rewards are terminal-only: $r_k = R(x_0, c)$ if $k = K - 1$ and $0$ otherwise. Because $s_{k+1}$ is a deterministic afterstate, the action-value function satisfies $Q(s_k, x_{t_{k+1}}) = V(x_{t_{k+1}}, t_{k+1}, c)$ with terminal boundary $V(x_0, 0, c) = R(x_0, c)$.

Classical RL offers two paradigms for policy improvement at $s_k$. Given a deterministic policy $\mu_\theta(s_k)$ and a differentiable critic $Q(s_k, x)$, Deterministic Policy Gradient (DPG; \citealp{silver2014deterministic}) updates $\theta$ along $J_\theta(\mu_\theta(s_k))^\top \nabla_x Q(s_k, x)\big|_{x = \mu_\theta{(s_k)}}$, where $J_\theta(\cdot)$ is the Jacobian matrix of the parameters $\theta$. When $R$ or $Q$ is non-differentiable, stochastic policy-gradient methods instead sample rollouts $\tau \sim \pi_{\theta_{\mathrm{old}}}$ and maximize the clipped proximal surrogate \citep{schulman2017proximal,liu2026flow}:
\begin{equation}
\mathcal{J}_{\mathrm{prox}}(\theta) = \mathbb{E}_{\tau \sim \pi_{\theta_{\mathrm{old}}}} \!\left[\frac{1}{K}\sum_{k=0}^{K-1} \ell_{\mathrm{clip}}\!\big(\rho_k(\theta; x_{t_{k+1}}), A_k\big)\right],
\label{eq:ppo-obj}
\end{equation}
where $\ell_{\mathrm{clip}}(\rho, A) = \min(\rho A, \mathrm{clip}(\rho, 1 - \epsilon, 1 + \epsilon) A)$, $\rho_k(\theta; x) = (\pi_\theta(x \mid s_k) / \pi_{\theta_{\mathrm{old}}}(x \mid s_k))$ is the per-dimension likelihood ratio, and $A_k$ assigns step-level credit.

\subsection{Flow Maps}
\label{sec:bg-flowmaps}

Flow maps \citep{song2023consistency,kim2024consistency,boffi2024flow,boffi2026build} amortize PF-ODE integration into a two-time operator $F^\theta(x_t, t, u)$ ($0 \le u \le t \le 1$) mapping $x_t$ at source time $t$ directly to $x_u$ at target time $u$:
\begin{equation}
  F^\theta(x_t, t, u) \triangleq x_t + \int_t^u v_\theta(x_\tau, \tau)\,\mathrm{d}\tau = x_u.
  \label{eq:flowmap-def}
\end{equation}
Parameterizing $F_\phi(x_t, t, u) = x_t + (u - t)u_\phi(x_t, t, u)$ via average velocity \citep{boffi2024flow,geng2026mean} enforces $F_\phi(x_t, t, t) = x_t$ and $\partial_u F_\phi(x_t, t, u)\big|_{u=t} = u_\phi(x_t, t, t)$. At $u = 0$, $F_\phi(x_t, t, 0) = \hat{x}_0$ yields one step generation \citep{sabour2025test,holderrieth2026diamond}.

A diversity of methods have been proposed to learn flow maps either by distillation from pretrained flow and diffusion models or from scratch via self-distillation \citep{salimans2022progressive,song2023consistency,kim2024consistency,frans2025one,lu2025simplifying,geng2026mean,sabour2026align}. Common choices enforce compositional, Lagrangian, or Eulerian consistency on $0 \le u \le m \le t \le 1$ \citep{boffi2024flow,boffi2026build,dieleman2026flowmaps}:
\begin{align}
  \mathcal{L}_{\mathrm{comp}} &= \mathbb{E}\big[\|F_\phi(x_t, t, u) - F_\phi(F_\phi(x_t, t, m), m, u)\|^2\big], \label{eq:fm-comp} \\
  \mathcal{L}_{\mathrm{Lag}} &= \mathbb{E}\big[\|\partial_u F_\phi(x_t, t, u) - v_\theta(F_\phi(x_t, t, u), u)\|^2\big], \label{eq:fm-lag} \\
  \mathcal{L}_{\mathrm{Eul}} &= \mathbb{E}\big[\|\partial_t F_\phi(x_t, t, u) + \nabla_x F_\phi(x_t, t, u)v_\theta(x_t, t)\|^2\big]. \label{eq:fm-eul}
\end{align}
With $u_\phi(x_t, t, t) = v_\theta(x_t, t)$, minimizing any of \cref{eq:fm-comp,eq:fm-lag,eq:fm-eul} uniquely recovers $F^\theta$; practical distillation applies stop-gradient operators to target terms to avoid higher-order derivatives \citep{lu2025simplifying,boffi2024flow,sabour2026align}.

\section{Method}
\label{sec:method}

In this section, we present \emph{Flow Map Policy Iteration (FMPI)}, an online actor--critic framework for aligning diffusion models with terminal rewards as in \cref{fig:method-overview}. 
First, we construct a deterministic critic for the diffusion ODE policy by composing a learned flow map with any terminal reward. 
Second, we estimate action gradients via Zeroth-Order Deterministic Policy Gradient (ZDPG; \citealp{kumar2020zeroth,saglam2024compatible}) along a marginal-preserving reverse SDE. 
We show that this deterministic update reduces directly to a standard stochastic policy gradient with exact, zero-mean step-level credit and no prompt groups. 
Finally, we alternate online flow map evaluation with policy improvement in a closed policy iteration loop.

\subsection{Off-Policy Evaluation via Flow Maps}
\label{sec:method-td-bridge}

We next discuss how to do policy evaluation via flow maps.
At inference time, diffusion models generate samples via deterministic ODE trajectories, so policy evaluation should naturally target this deterministic ODE policy $\mu_\theta^{\mathrm{ODE}}$. 
Prior branching methods such as TempFlow-GRPO \citep{he2026tempflow} actually follow this principle by explicitly unrolling multi-step ODE trajectories from every branched state to $t = 0$.

By definition, the action-value function of a target policy $\pi$ is the expected cumulative future reward from the current state action pair, $Q^\pi(s_k, x_{t_{k+1}}) = \mathbb{E}_\pi[R(x_0)\mid s_k, x_{t_{k+1}}]$.
Following the diffusion MDP setting introduced in the background and taking the deterministic ODE as the target policy, the conditional endpoint distribution collapses to a point mass:
\begin{equation}
\begin{aligned}
  Q^{\mu^{\mathrm{ODE{}}}_\theta}(s_k, x_{t_{k+1}}) &= \int R(x_0)\,\delta(x_0 - F_\theta(x_{t_{k+1}}, t_{k+1}, 0))\,\mathrm{d}x_0 \\
  &= R(F_\theta(x_{t_{k+1}}, t_{k+1}, 0)),
\end{aligned}
\label{eq:bellman-pullback}
\end{equation}
where $F_\theta(\cdot,\cdot , 0)$ denotes the ODE map that integrates $\mu_\theta^{\mathrm{ODE}}$ down to $t = 0$. 
Because a flow map directly parameterizes the integral of the ODE, we can avoid multi-step integration by approximating $F_\theta$ with a learned flow map $F_\phi$, defining our single-jump off-policy deterministic critic as:
\begin{equation}
  Q_\phi(s_k, x_{t_{k+1}}) = R\big(F_\phi(x_{t_{k+1}}, t_{k+1}, 0)\big).
  \label{eq:q-surrogate}
\end{equation}

How should we train this critic $Q_\phi$? 
Classical methods like DDPG\citep{silver2014deterministic,lillicrap2015continuous} updates an off-policy critic on transitions $(s_k, x_{t_{k+1}}, r_k, s_{k+1})$ via the deterministic TD backup
\begin{equation}
  Q_\phi(s_k, x_{t_{k+1}}) \leftarrow r_k + \operatorname{sg}\!(Q_\phi(s_{k+1}, \mu_\theta^{\mathrm{ODE}}(s_{k+1}))),
  \label{eq:ddpg-backup}
\end{equation}
bootstrapping future values along the deterministic target policy.
Whereas DDPG relies on exploratory behavior policies to interact with an unknown environment and cover off-policy transitions, diffusion models can directly synthesize exploratory states in closed form via forward Gaussian interpolation $x_{t_{k+1}} = (1 - t_{k+1})x_0 + t_{k+1}, x_1 \sim p_{t_{k+1}}$. 
Because $F_\phi(x_0, 0, 0) = x_0$ automatically satisfies the terminal boundary, substituting \cref{eq:q-surrogate} for $k < K - 1$ ($r_k = 0$) shows that state-space flow map bootstrapping is sufficient for the Bellman fixed point \cref{eq:ddpg-backup} to hold for any terminal reward $R$ (see \cref{app:fmpi-final-flowmap} for details):
\begin{equation}
F_\phi(x_{t_{k+1}}, t_{k+1}, 0) \leftarrow \operatorname{sg}\!\big(F_\phi(\mu_\theta^{\mathrm{ODE}}(s_{k+1}), t_{k+2}, 0)\big).
\label{eq:fm-bootstrap}
\end{equation}
Crucially, because \cref{eq:fm-bootstrap} depends only on the policy dynamics and never queries $R$, the learned flow map $F_\phi$ is completely reward-free. Consequently, $Q_\phi$ transfers zero-shot to arbitrary or composite terminal rewards without retraining a reward-specific critic.
\begin{algorithm}[!t]
\caption{flow map Policy Iteration (FMPI)}
\label{alg:fmgpi}
\begin{algorithmic}[1]
  \INPUT Initial policy $\pi_{\theta_0}$, distilled flow map $F_{\phi_0}$, reward $R$, horizon $K$, critic step size $\eta_\phi$.
  \FOR{iteration $m = 0, 1, \dots, M - 1$}
    \STATE Sample prompts $\{c_b\}_{b=1}^B$ and initial noise $x_{b,t_0} \sim \mathcal{N}(0, I_d)$ at $t_0 = 1$.
    \FOR{step $k = 0, \dots, K - 1$}
      \STATE Sample $\varepsilon_{b,k} \sim \mathcal{N}(0, I_d)$ and step $x_{b,t_{k+1}} \equiv x_{b,t_{k+1}}^+ = \mu_{\theta_m}(s_{b,k}) + \sigma_k \varepsilon_{b,k}$ (\cref{eq:sde-step}).
      \STATE Record reflected state $x_{b,t_{k+1}}^- = 2\mu_{\theta_m}(s_{b,k}) - x_{b,t_{k+1}}^+$.
    \ENDFOR
    \FOR{each evaluated step $k$}
    \STATE {\setlength{\fboxsep}{2pt}\colorbox{algogreen}{%
      \parbox[t]{\dimexpr\linewidth-2\fboxsep\relax}{\raggedright Compute step-level credit (\cref{eq:sym-adv}):\\[-0.1ex]
      \mbox{\small $A_{b,k} \leftarrow \tfrac{1}{2}\big[Q_{\phi_m}(s_{b,k},\!x_{b,t_{k+1}}^+\!) \!-\! Q_{\phi_m}(s_{b,k},\!x_{b,t_{k+1}}^-\!)\big]$.}}%
    }}
  \ENDFOR
    \STATE Update $\phi_{m+1}$ from $\phi_m$ by minimizing $\mathcal{L}_{\mathrm{FM}}(\phi;\, v_{\theta_m})$ (\cref{eq:online-pe}).
    \STATE Update $\theta_{m+1}$ from $\theta_m$ by maximizing $\mathcal{J}_{\mathrm{prox}}(\theta)$ (\cref{eq:ppo-obj}).
  \ENDFOR
\end{algorithmic}
\end{algorithm}

\subsection{Step Credit Assignment via Zeroth-Order Deterministic Policy Gradient}
\label{sec:method-sym}

Next, we show how to use our off-policy critic to help policy improvement.
Given the deterministic critic $Q_\phi$ in \cref{eq:q-surrogate}, Deterministic Policy Gradient (DPG; \citealp{silver2014deterministic}) updates the ODE step $\mu_\theta^{\mathrm{ODE}}(s_k)$ along the analytical gradient
\begin{equation}
g_k^{\mathrm{ODE}}
= J_\theta\!\big(\mu_\theta^{\mathrm{ODE}}(s_k)\big)^\top
\left.\nabla_x Q_\phi(s_k, x)\right|_{x = \mu_\theta^{\mathrm{ODE}}(s_k)}.
\label{eq:ode-dpg}
\end{equation}
In practice, however, analytical action gradients $\nabla_x Q_\phi$ are often unavailable or unreliable. Many alignment rewards (e.g., OCR scores and VLM judges) are non-differentiable. Even when $R$ is differentiable, value-fitted neural critics in DPG generally lack accurate action gradients and can yield misaligned updates \citep{silver2014deterministic,saglam2024compatible}.
To estimate action gradients without differentiating $Q_\phi$, Zeroth-Order Deterministic Policy Gradient (ZDPG; \citealp{kumar2020zeroth,saglam2024compatible}) replaces $\nabla_x Q_\phi$ with the gradient of a Gaussian-smoothed critic:
\begin{lemma}[Zeroth-Order Gradient Estimates; \citealp{nesterov2017random,kumar2020zeroth}; \cref{app:zdpg}]
\label{lem:zdpg}
\label{prop:zero-order-dpg}
\label{prop:stein-alignment}
Fix $s_k \in \mathcal{S}$ and $\sigma_k > 0$. Define the Gaussian-smoothed critic $\widetilde{Q}_\phi(s_k, x) \triangleq \mathbb{E}_{\varepsilon_k \sim \mathcal{N}(0, I_d)}[Q_\phi(s_k, x + \sigma_k \varepsilon_k)]$, and let $x^\pm = x \pm \sigma_k \varepsilon_k$. For any measurable $Q_\phi(s_k, \cdot)$ with $\mathbb{E}_{\varepsilon_k}[Q_\phi(s_k, x^+)^2] < \infty$, $\widetilde{Q}_\phi(s_k, x)$ is differentiable in $x$, with
\begin{equation}
\nabla_x \widetilde{Q}_\phi(s_k, x) = \mathbb{E}_{\varepsilon_k}\!\left[\frac{Q_\phi(s_k, x^+) - Q_\phi(s_k, x^-)}{2\sigma_k}\,\varepsilon_k\right].
\label{eq:smoothed-dpg}
\end{equation}
\end{lemma}

\paragraph{Marginal-Aligned Perturbations via Reverse SDE.}
Applying \cref{lem:zdpg} in practice raises a distribution-shift issue. Because the flow map $F_\phi$ is trained along the forward marginals $p_t$, the critic $Q_\phi$ remains reliable only when the perturbed states $x^\pm$ stay on $p_t$. Yet the deterministic step $\mu_\theta^{\mathrm{ODE}}(s_k)$ already maps $p_{t_k}$ onto $p_{t_{k+1}}$. Naively adding Gaussian noise around it inflates variance and drives the denoising trajectory off manifold. To inject Gaussian perturbations without leaving $p_t$, we turn to the marginal-preserving reverse-time SDE:
\begin{proposition}[Marginal-Aligned Rollout]
\label{prop:critic-sde}
Let $v_\theta$ generate the linear-interpolant marginal path $p_t$ on $t \in (0, 1]$ via the PF-ODE (\cref{eq:pf-ode}). For any noise schedule $\beta_t \ge 0$, the reverse-time SDE running backward from $t = 1$ to $t = 0$,
\begin{equation}
\mathrm{d}x_t = \Big[v_\theta(x_t, t, c) + \frac{\beta_t^2}{2t}\hat{x}_1(x_t, t)\Big]\mathrm{d}t + \beta_t\,\mathrm{d}\bar{w}_t,
\label{eq:rev-sde-cont}
\end{equation}
with $\hat{x}_1(x_t, t) = x_t + (1 - t)v_\theta(x_t, t, c)$ and reverse-time Wiener process $\bar{w}_t$, preserves the exact marginal distribution $p_t$ for all $t \in (0, 1]$.
\end{proposition}

\begin{figure*}[!t]
  \centering
  \includegraphics[width=\textwidth,clip]{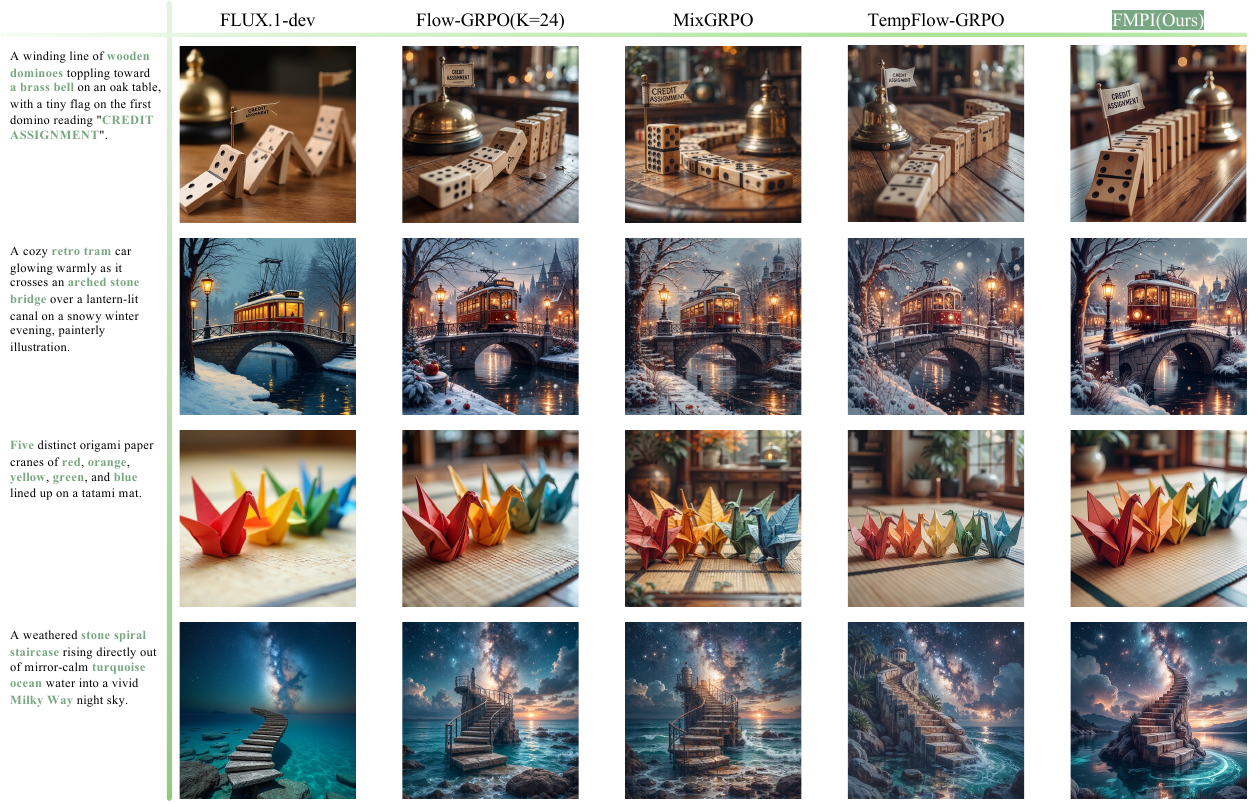}
  \vspace{-1.4ex}
  \caption{Qualitative comparison on FLUX.1-dev ($20$-step ODE) across text-rendering, painterly, object-counting, and surreal aesthetic prompts. \ours{} improves text accuracy, color/count fidelity, and visual coherence without over-saturation.}
  \label{fig:qualitative-main}
\end{figure*}

Discretizing \cref{eq:rev-sde-cont} yields a Gaussian rollout policy \citep{song2020score,liu2026flow} $\pi_\theta(x_{t_{k+1}} \mid s_k) = \mathcal{N}(\mu_\theta^{\mathrm{SDE}}(s_k), \sigma_k^2 I_d)$ with drift
\begin{equation}
\mu_\theta^{\mathrm{SDE}}(s_k) = x_{t_k} - \Big[v_\theta(x_{t_k}, t_k, c) + \frac{\beta_k^2}{2t_k}\hat{x}_1(x_{t_k}, t_k)\Big] h_k.
\label{eq:sde-step}
\end{equation}
This rollout naturally supplies the symmetric pair required by \cref{lem:zdpg}. At step $k$, the SDE draws $x_{t_{k+1}}^+ = \mu_\theta^{\mathrm{SDE}}(s_k) + \sigma_k \varepsilon_k$ ($\varepsilon_k \sim \mathcal{N}(0, I_d)$), and reflecting it across the drift gives $x_{t_{k+1}}^- = \mu_\theta^{\mathrm{SDE}}(s_k) - \sigma_k \varepsilon_k$ at no extra policy cost. Since $\varepsilon_k$ is symmetric, both states follow $\pi_\theta(\cdot \mid s_k)$ and remain aligned with $p_{t_{k+1}}$.
One difference remains: evaluating \cref{lem:zdpg} on $x_{t_{k+1}}^\pm$ estimates the smoothed gradient at $\mu_\theta^{\mathrm{SDE}}(s_k)$, whereas \cref{eq:ode-dpg} calls for the gradient at $\mu_\theta^{\mathrm{ODE}}(s_k)$. Fortunately, the two centers differ only by $-\frac{\sigma_k^2}{2t_k}\hat{x}_1(x_{t_k}, t_k)$, which is a bounded, second-order $O(\sigma_k^2)$ shift (\cref{app:zdpg-err}). Substituting this on-manifold estimate into \cref{eq:ode-dpg} therefore yields an aligned ODE-ZDPG update:
\begin{equation}
\begin{aligned}
\widehat{g}_k^{\,\mathrm{ODE}}
&= J_\theta\big(\mu_\theta^{\mathrm{ODE}}(s_k)\big)^\top \\
&\quad \mathbb{E}_{\varepsilon_k}\![\frac{Q_\phi(s_k, x_{t_{k+1}}^+) - Q_\phi(s_k, x_{t_{k+1}}^-)}{2\sigma_k}\,\varepsilon_k].
\end{aligned}
\label{eq:ode-zdpg}
\end{equation}

\paragraph{From ODE-ZDPG to Stochastic Policy Gradient.}
At first glance, \cref{eq:ode-zdpg} still requires differentiating through the deterministic ODE Jacobian $J_\theta(\mu_\theta^{\mathrm{ODE}}(s_k))$. Because $\hat{x}_1(x_{t_k}, t_k)$ in \cref{eq:sde-step} is affine in $v_\theta$, the SDE and ODE drifts share collinear parameter Jacobians, $J_\theta(\mu_\theta^{\mathrm{SDE}}(s_k)) \propto J_\theta(\mu_\theta^{\mathrm{ODE}}(s_k))$. Combining this with the Gaussian score of $\pi_\theta$ converts \cref{eq:ode-zdpg} directly into a standard stochastic policy gradient:
\begin{theorem}[Step-Level Credit Assignment from ZDPG]
\label{thm:zdpg-spg}
Under the Gaussian rollout policy $\pi_\theta(x_{t_{k+1}} \mid s_k) = \mathcal{N}(\mu_\theta^{\mathrm{SDE}}(s_k), \sigma_k^2 I_d)$ with $\sigma_k > 0$ independent of $\theta$, the ODE-ZDPG update in \cref{eq:ode-zdpg} equals a stochastic policy gradient (proof in \cref{app:fmpi-final-theorem43}:
\begin{equation}
\widehat{g}_k^{\,\mathrm{ODE}} = \frac{1}{\kappa_k}\,\mathbb{E}_{\varepsilon_k}\!\left[A_k^{\mathrm{sym}}(s_k, \varepsilon_k)\,\nabla_\theta \log \pi_\theta(x_{t_{k+1}}^+ \mid s_k)\right],
\label{eq:zdpg-spg}
\end{equation}
where $\kappa_k = 1 + \beta_k^2(1 - t_k)/(2t_k) > 0$ and the induced symmetric step credit is
\begin{equation}
A_k^{\mathrm{sym}}(s_k, \varepsilon_k) \triangleq \frac{1}{2}\!\left[Q_\phi(s_k, x_{t_{k+1}}^+) - Q_\phi(s_k, x_{t_{k+1}}^-)\right],
\label{eq:sym-adv}
\end{equation}
satisfying $\mathbb{E}_{\varepsilon_k}[A_k^{\mathrm{sym}}(s_k, \varepsilon_k)] = 0$.
\end{theorem}
\Cref{thm:zdpg-spg} bridges deterministic flow map evaluation and standard policy-gradient training. 
Rather than differentiating through the ODE Jacobian, we realize the ODE-ZDPG update along a single SDE rollout using the symmetric credit $A_k^{\mathrm{sym}}$. 
By symmetry, $A_k^{\mathrm{sym}}$ cancels the state baseline and first-order error terms (\cref{lem:zdpg}), delivering a zero-mean, low-variance step advantage without prompt groups or value models. 

\subsection{Online Flow Map Policy Iteration}
\label{sec:method-gpi}

In Generalized Policy Iteration \citep{sutton1998reinforcement}, policy evaluation and policy improvement alternate so that the critic tracks the evolving policy. 
Freezing the initial flow map $F_{\phi_0}$ corresponds to a single policy-improvement stage: as the generator drifts away from initialization, $F_{\phi_0}$ becomes stale and its spatial gradients gradually misalign with the current flow. 
We close the loop by alternating online flow map evaluation with policy updates in \cref{alg:fmgpi} and \cref{fig:method-overview}.

\paragraph{Online Flow Map Evaluation.}
At iteration $m$, after computing step credits under $F_{\phi_m}$, we update the flow map critic toward the current policy flow $F^{\theta_m}$ using a flow map distillation objective $\mathcal{L}_{\mathrm{FM}}(\phi;\, v_{\theta_m})$ in \cref{sec:bg-flowmaps} with the live velocity field $v_{\theta_m}$ as teacher:
\begin{equation}
  \phi_{m+1} \leftarrow \phi_m - \eta_\phi \nabla_\phi \mathcal{L}_{\mathrm{FM}}\big(\phi;\, v_{\theta_m}\big)\big|_{\phi = \phi_m}.
  \label{eq:online-pe}
\end{equation}
Here, the clean latents $x_0$ for forward Gaussian interpolation are drawn either from the rollout's own terminal samples or from curated reference images. In our main experiments, we instantiate $\mathcal{L}_{\mathrm{FM}}$ with continuous-time consistency distillation (sCM), while implementations of the other two flow map families in \cref{sec:bg-flowmaps} are provided in \cref{threefm}.

\paragraph{Policy Improvement.}
Given the step-level credits $\{A_k^{\mathrm{sym}}\}$ evaluated along the realized rollout transitions, we update the policy from $\theta_m$ to $\theta_{m+1}$ by maximizing the proximal clipped objective $\mathcal{J}_{\mathrm{prox}}(\theta)$  in \cref{eq:ppo-obj} as in Flow-GRPO \citep{liu2026flow}, completing one cycle of online flow map policy iteration.

\section{Experiments}
\label{sec:experiments}

\definecolor{bestgreen}{HTML}{9FD4A8}
\definecolor{secondgreen}{HTML}{DFF0E2}

\begin{table*}[!t]
\centering
\caption{Single-reward preference alignment on FLUX.1-dev trained with HPSv3. We report the training reward across $10/20/50$ sampling steps and four unseen reward models on HPDv2 test prompts, alongside zero-shot generalization on Pick-a-Pic prompts. \colorbox{bestgreen}{\textbf{Green}} and \colorbox{secondgreen}{\underline{light green}} mark the best and second-best RL methods.}
\label{tab:main}
\small
\setlength{\tabcolsep}{4pt}
\renewcommand{\arraystretch}{1.08}
\resizebox{\textwidth}{!}{%
\begin{tabular}{@{}l l ccc cccc ccccc@{}}
\toprule
\multirow{2}{*}{Method} & \multirow{2}{*}{Credit} & \multicolumn{3}{c}{Training reward: HPSv3$\uparrow$} & \multicolumn{4}{c}{Held-out reward models$\uparrow$ (in-domain prompts)} & \multicolumn{5}{c}{OOD prompts (Pick-a-Pic)$\uparrow$} \\
\cmidrule(lr){3-5} \cmidrule(lr){6-9} \cmidrule(lr){10-14}
 & & 10 steps & 20 steps & 50 steps & PickScore & ImageReward & HPSv2.1 & Aesthetic & HPSv3 & PickScore & ImageReward & HPSv2.1 & Aesthetic \\
\midrule
FLUX.1-dev (base) & -- & 12.82 & 13.41 & 13.53 & .876 & 1.048 & .303 & 6.21 & 9.62 & .862 & .943 & .297 & 6.09 \\
\midrule
Flow-GRPO ($K{=}8$) & group & 15.15 & 15.06 & 14.93 & \cellcolor{secondgreen}\underline{.886} & 1.200 & .337 & 6.45 & 11.00 & \cellcolor{secondgreen}\underline{.869} & 1.078 & .323 & 6.30 \\
Flow-GRPO ($K{=}24$) & group & 15.37 & 15.31 & 15.24 & \cellcolor{bestgreen}\textbf{.890} & \cellcolor{bestgreen}\textbf{1.236} & .347 & \cellcolor{secondgreen}\underline{6.46} & 11.54 & \cellcolor{bestgreen}\textbf{.870} & \cellcolor{bestgreen}\textbf{1.141} & \cellcolor{secondgreen}\underline{.332} & 6.31 \\
MixGRPO & group & 15.36 & 15.35 & 15.28 & .879 & 1.188 & .340 & 6.26 & 11.25 & .864 & 1.061 & .326 & 6.16 \\
TempFlow-GRPO & branch & \cellcolor{secondgreen}\underline{15.51} & \cellcolor{secondgreen}\underline{15.52} & \cellcolor{secondgreen}\underline{15.47} & .885 & 1.216 & \cellcolor{secondgreen}\underline{.350} & \cellcolor{secondgreen}\underline{6.46} & \cellcolor{secondgreen}\underline{11.73} & .864 & 1.116 & \cellcolor{bestgreen}\textbf{.333} & \cellcolor{secondgreen}\underline{6.35} \\
\ours{} & flowmap & \cellcolor{bestgreen}\textbf{15.62} & \cellcolor{bestgreen}\textbf{15.62} & \cellcolor{bestgreen}\textbf{15.58} & .885 & \cellcolor{secondgreen}\underline{1.235} & \cellcolor{bestgreen}\textbf{.351} & \cellcolor{bestgreen}\textbf{6.59} & \cellcolor{bestgreen}\textbf{11.79} & .867 & \cellcolor{secondgreen}\underline{1.124} & \cellcolor{bestgreen}\textbf{.333} & \cellcolor{bestgreen}\textbf{6.51} \\
\bottomrule
\end{tabular}%
}
\end{table*}

\subsection{Experimental Setup}
\label{sec:exp-setup}

\paragraph{Models, Datasets, and Rewards.}
Following the experimental protocol of Flow-GRPO \cite{liu2026flow} for fair comparison, we adopt FLUX.1-dev \cite{flux2024} as our primary backbone. We train on prompts from HPDv2 \cite{wu2023human} and evaluate in-domain on the HPDv2 test set as well as out-of-distribution (OOD) on Pick-a-Pic prompts \cite{kirstain2023pick}. For training and held-out evaluation, we employ five reward models: HPSv3 \cite{ma2025hpsv3}, PickScore \cite{kirstain2023pick}, ImageReward \cite{xu2023imagereward}, HPSv2.1 \cite{wu2023human}, and LAION Aesthetic \cite{schuhmann2022laion}. 
In our main experiments, we initialize the critic with a flow map warm-started via sCM\cite{lu2025simplifying} on the base model.
Results for other flow maps families and additional setup details are provided in \cref{app:exp-details}. \cref{fig:qualitative-main} shows some visualization results.
\begin{figure}[!t]
  \centering
  \includegraphics[width=\columnwidth]{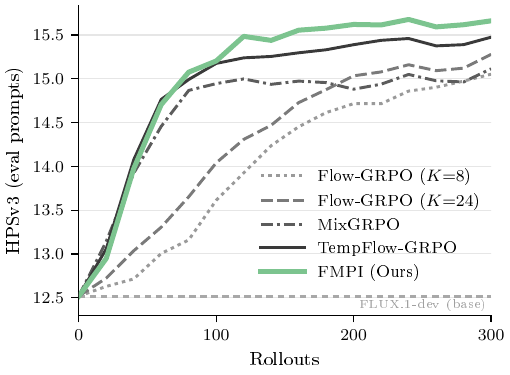}
  \caption{Single-reward training curves on FLUX.1-dev (HPSv3 on held-out evaluation prompts vs.\ rollouts).}
  \label{fig:flux-single-curves}
\end{figure}

\begin{figure*}[!t]
  \centering
  \includegraphics[width=0.98\textwidth]{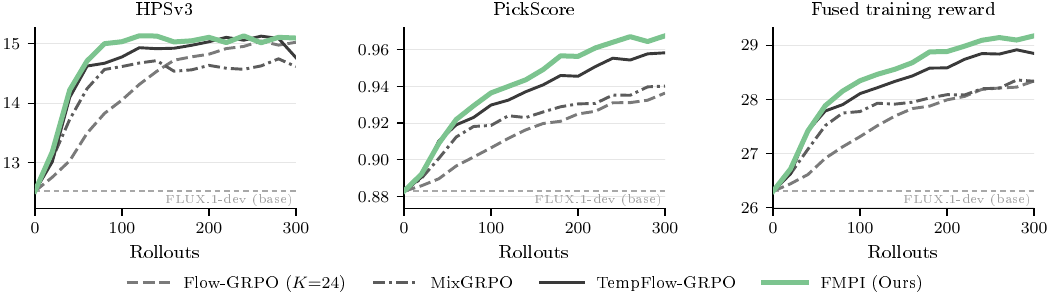}
  \vspace{-1.6ex}
  \caption{Two-reward training dynamics on FLUX.1-dev ($\text{HPSv3} + \text{PickScore}$) across individual components and the fused objective.}
  \label{fig:multireward-hpspick}
  \label{fig:app-multireward-hpspick}
\end{figure*}

\begin{figure*}[!t]
  \centering
  \includegraphics[width=0.98\textwidth]{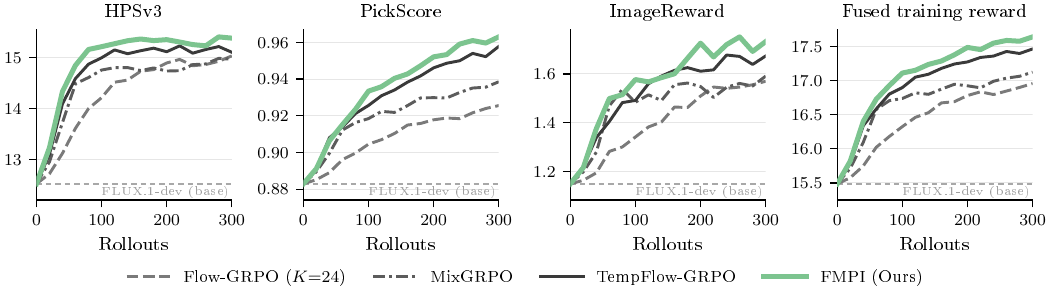}
  \vspace{-1.6ex}
  \caption{Three-reward training dynamics on FLUX.1-dev ($\text{HPSv3} + \text{PickScore} + \text{ImageReward}$) across individual components and the fused objective.}
  \label{fig:multireward-curves}
\end{figure*}

\subsection{Teacher Reward Alignment Results}
\paragraph{Single Reward Alignment}
\label{sec:exp-single}
\ours{} achieves the highest HPSv3 at all three inference budgets in \cref{tab:main}.
At $20$ steps, it improves the base model from $13.41$ to $15.62$, exceeding Flow-GRPO ($K=24$) by $0.31$ and TempFlow-GRPO by $0.10$.
The advantage persists at $10$ and $50$ steps, so the gain does not depend on increasing the inference budget.
\Cref{fig:flux-single-curves} also shows faster progress in rollout iterations.
\ours{} reaches HPSv3 $15.0$ at rollout $80$, compared with $100$ for TempFlow-GRPO and $200$ for Flow-GRPO ($K=24$).
Flow-GRPO ($K=8$) requires $300$ rollouts to reach the same threshold.
These results show that one sampled trajectory per prompt suffices for effective alignment with flow map credit.

\paragraph{Unseen Rewards and Prompts}
\label{sec:unsee}
The gains extend to evaluators and prompts outside the training objective (\cref{tab:main}).
\ours{} attains the highest in-domain HPSv2.1 and Aesthetic scores, and the second-highest ImageReward.
On Pick-a-Pic prompts, it reaches HPSv3 $11.79$, compared with $9.62$ for the base model and $11.73$ for TempFlow-GRPO.
It also leads in OOD Aesthetic and ties for the best HPSv2.1.
The strongest Flow-GRPO configuration retains the best PickScore and ImageReward, so the gains are concentrated in HPS-based and aesthetic scores.

\paragraph{Multi-Reward Alignment}
\label{sec:exp-multi}
Because the flow map is distilled independently of $R$, FMPI extends to composite rewards by scoring the same predicted endpoint with the combined objective. Under HPSv3 $+$ PickScore, \ours{} ranks first across all five metrics in \cref{tab:multireward}, lifting held-out ImageReward to 1.487 versus 1.392 for TempFlow-GRPO. Adding ImageReward preserves this lead: \ours{} reaches 15.42 on HPSv3 and 1.646 on ImageReward, ties TempFlow-GRPO on PickScore (.951), and ranks first on both held-out metrics (HPSv2.1 and Aesthetic). The component trajectories in \cref{fig:multireward-hpspick,fig:multireward-curves} confirm balanced progress across all constituent rewards and the highest final fused objective, with HPSv3 saturating early while PickScore and ImageReward continue to climb throughout training.

\begin{table}[!t]
\centering
\caption{Multi-reward alignment on FLUX.1-dev ($20$ steps, HPDv2 test prompts; Pick.\ = PickScore, IR = ImageReward, Aes.\ = Aesthetic; remaining columns evaluate unseen rewards).}
\label{tab:multireward}
\footnotesize
\setlength{\tabcolsep}{4.0pt}
\renewcommand{\arraystretch}{1.06}
\resizebox{\columnwidth}{!}{%
\begin{tabular}{@{}l ccccc@{}}
\toprule
Method & HPSv3$\uparrow$ & Pick.$\uparrow$ & IR$\uparrow$ & HPSv2.1$\uparrow$ & Aes.$\uparrow$ \\
\midrule
FLUX.1-dev (base) & 13.41 & .876 & 1.048 & .303 & 6.21 \\
\midrule
\multicolumn{6}{@{}l}{\textit{Trained on HPSv3 + PickScore}} \\
\hspace{0.4em}Flow-GRPO ($K{=}24$) & \cellcolor{secondgreen}\underline{15.09} & .930 & 1.361 & \cellcolor{secondgreen}\underline{.351} & 6.68 \\
\hspace{0.4em}MixGRPO & 14.97 & .938 & 1.391 & .347 & 6.57 \\
\hspace{0.4em}TempFlow-GRPO & 15.02 & \cellcolor{secondgreen}\underline{.952} & \cellcolor{secondgreen}\underline{1.392} & .349 & \cellcolor{secondgreen}\underline{6.72} \\
\hspace{0.4em}\ours{} & \cellcolor{bestgreen}\textbf{15.19} & \cellcolor{bestgreen}\textbf{.962} & \cellcolor{bestgreen}\textbf{1.487} & \cellcolor{bestgreen}\textbf{.358} & \cellcolor{bestgreen}\textbf{6.85} \\
\midrule
\multicolumn{6}{@{}l}{\textit{Trained on HPSv3 + PickScore + ImageReward}} \\
\hspace{0.4em}Flow-GRPO ($K{=}24$) & \cellcolor{secondgreen}\underline{15.15} & .919 & 1.432 & .353 & 6.63 \\
\hspace{0.4em}MixGRPO & 15.11 & \cellcolor{secondgreen}\underline{.931} & 1.489 & .355 & 6.69 \\
\hspace{0.4em}TempFlow-GRPO & \cellcolor{secondgreen}\underline{15.15} & \cellcolor{bestgreen}\textbf{.951} & \cellcolor{secondgreen}\underline{1.598} & \cellcolor{secondgreen}\underline{.360} & \cellcolor{secondgreen}\underline{6.75} \\
\hspace{0.4em}\ours{} & \cellcolor{bestgreen}\textbf{15.42} & \cellcolor{bestgreen}\textbf{.951} & \cellcolor{bestgreen}\textbf{1.646} & \cellcolor{bestgreen}\textbf{.363} & \cellcolor{bestgreen}\textbf{6.81} \\
\bottomrule
\end{tabular}%
}
\end{table}

\begin{figure*}[!t]
  \centering
  \includegraphics[width=0.98\textwidth,clip]{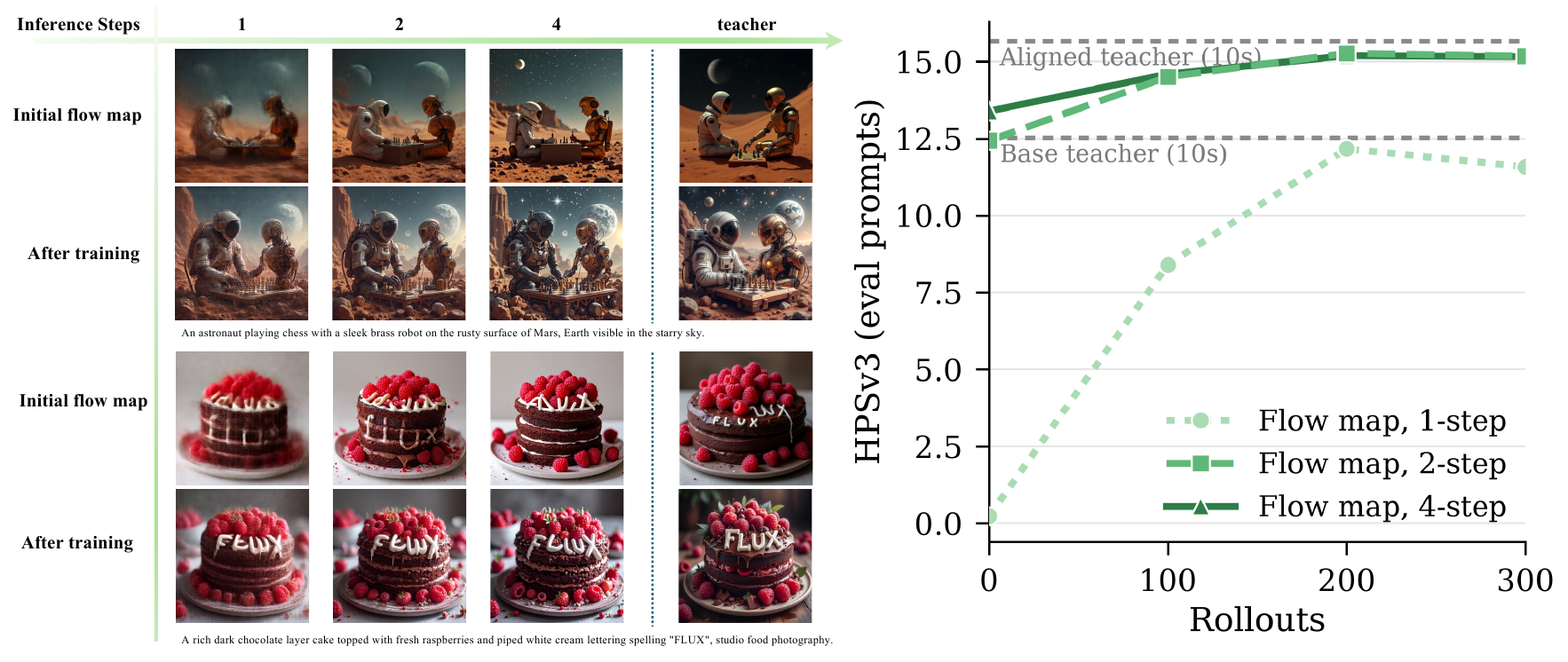}
  \vspace{-1.4ex}
  \caption{Online flow map tracking and progressive few-step generation on FLUX.1-dev. \textbf{Left:} Seed-locked progression across $1, 2,$ and $4$ flow map inference steps alongside the $10$-step teacher, comparing the initial flow map ($F_{\phi_0}$) against the online-updated flow map after \ours{} training ($F_{\phi_{300}}$). \textbf{Right:} Standalone $x_1 \to \hat{x}_0$ jump HPSv3 of $F_{\phi_m}$ across $1, 2,$ and $4$ steps tracks the improving policy over rollouts.}
  \label{fig:flowmap-online}
  \label{fig:flowmap-hero}
\end{figure*}

\subsection{Student Online Adaptation}
\label{sec:exp-analysis}
The online flow map improves its own generation quality as the policy is optimized as in \cref{fig:flowmap-online}.
We evaluate $F_{\phi_m}$ directly from initial noise using $1$, $2$, or $4$ inference steps.
By rollout $200$, one-step HPSv3 increases from $0.23$ to $12.16$, approaching the base ten-step teacher's $12.52$.
The two- and four-step scores reach $15.27$ and $15.19$, respectively, compared with $15.66$ for the final aligned teacher.
The fixed-noise examples at rollout $300$ show corresponding changes in scene structure and detail, with the two- and four-step outputs resembling the aligned teacher.
These results show that online policy evaluation also produces a preference-aligned few-step generator.

%
%
%
%
%
%
%
%

\FloatBarrier
\bibliography{bib/references}

@book{sutton1998reinforcement,
  title={Reinforcement learning: An introduction},
  author={Sutton, Richard S and Barto, Andrew G and Barto, Andrew},
  volume={1},
  number={1},
  year={1998},
  publisher={MIT press, Cambridge}
}

@article{schulman2017proximal,
  title={Proximal policy optimization algorithms},
  author={Schulman, John and Wolski, Filip and Dhariwal, Prafulla and Radford, Alec and Klimov, Oleg},
  journal={arXiv preprint arXiv:1707.06347},
  year={2017}
}

@article{ho2020denoising,
  title={Denoising diffusion probabilistic models},
  author={Ho, Jonathan and Jain, Ajay and Abbeel, Pieter},
  journal={Advances in neural information processing systems},
  volume={33},
  pages={6840--6851},
  year={2020}
}

@article{song2020score,
  title={Score-based generative modeling through stochastic differential equations},
  author={Song, Yang and Sohl-Dickstein, Jascha and Kingma, Diederik P and Kumar, Abhishek and Ermon, Stefano and Poole, Ben},
  journal={arXiv preprint arXiv:2011.13456},
  year={2020}
}

@article{lipman2022flow,
  title={Flow matching for generative modeling},
  author={Lipman, Yaron and Chen, Ricky TQ and Ben-Hamu, Heli and Nickel, Maximilian and Le, Matt},
  journal={arXiv preprint arXiv:2210.02747},
  year={2022}
}

@article{liu2022flow,
  title={Flow straight and fast: Learning to generate and transfer data with rectified flow},
  author={Liu, Xingchao and Gong, Chengyue and Liu, Qiang},
  journal={arXiv preprint arXiv:2209.03003},
  year={2022}
}

@article{albergo2025stochastic,
  title={Stochastic interpolants: A unifying framework for flows and diffusions},
  author={Albergo, Michael and Boffi, Nicholas M and Vanden-Eijnden, Eric},
  journal={Journal of Machine Learning Research},
  volume={26},
  number={209},
  pages={1--80},
  year={2025}
}

@article{salimans2022progressive,
  title={Progressive distillation for fast sampling of diffusion models},
  author={Salimans, Tim and Ho, Jonathan},
  journal={arXiv preprint arXiv:2202.00512},
  year={2022}
}

@article{song2023consistency,
  title={Consistency models},
  author={Song, Yang and Dhariwal, Prafulla and Chen, Mark and Sutskever, Ilya},
  journal={arXiv preprint arXiv:2303.01469},
  year={2023}
}

@inproceedings{kim2024consistency,
  title={Consistency trajectory models: Learning probability flow ode trajectory of diffusion},
  author={Kim, Dongjun and Lai, Chieh-Hsin and Liao, WeiHsiang and Murata, Naoki and Takida, Yuhta and Uesaka, Toshimitsu and He, Yutong and Mitsufuji, Yuki and Ermon, Stefano},
  booktitle={International Conference on Learning Representations},
  volume={2024},
  pages={44493--44525},
  year={2024}
}

@inproceedings{frans2025one,
  title={One step diffusion via shortcut models},
  author={Frans, Kevin and Hafner, Danijar and Levine, Sergey and Abbeel, Pieter},
  booktitle={International Conference on Learning Representations},
  volume={2025},
  pages={34668--34684},
  year={2025}
}

@inproceedings{lu2025simplifying,
  title={Simplifying, stabilizing and scaling continuous-time consistency models},
  author={Lu, Cheng and Song, Yang},
  booktitle={International Conference on Learning Representations},
  volume={2025},
  pages={50611--50649},
  year={2025}
}

@article{boffi2024flow,
  title={Flow map matching with stochastic interpolants: A mathematical framework for consistency models},
  author={Boffi, Nicholas M and Albergo, Michael S and Vanden-Eijnden, Eric},
  journal={arXiv preprint arXiv:2406.07507},
  year={2024}
}

@article{boffi2026build,
  title={How to build a consistency model: Learning flow maps via self-distillation},
  author={Boffi, Nicholas and Albergo, Michael and Vanden-Eijnden, Eric},
  journal={Advances in Neural Information Processing Systems},
  volume={38},
  pages={33346--33382},
  year={2026}
}

@article{geng2026mean,
  title={Mean flows for one-step generative modeling},
  author={Geng, Zhengyang and Deng, Mingyang and Bai, Xingjian and Kolter, Zico and He, Kaiming},
  journal={Advances in Neural Information Processing Systems},
  volume={38},
  pages={75460--75482},
  year={2026}
}

@article{sabour2026align,
  title={Align your flow: Scaling continuous-time flow map distillation},
  author={Sabour, Amirmojtaba and Fidler, Sanja and Kreis, Karsten},
  journal={Advances in Neural Information Processing Systems},
  volume={38},
  pages={146459--146512},
  year={2026}
}

@article{sabour2025test,
  title={Test-time scaling of diffusions with flow maps},
  author={Sabour, Amirmojtaba and Albergo, Michael S and Domingo-Enrich, Carles and Boffi, Nicholas M and Fidler, Sanja and Kreis, Karsten and Vanden-Eijnden, Eric},
  journal={arXiv preprint arXiv:2511.22688},
  year={2025}
}

@article{holderrieth2026diamond,
  title={Diamond maps: Efficient reward alignment via stochastic flow maps},
  author={Holderrieth, Peter and Chen, Douglas and Eyring, Luca and Shah, Ishin and Anantharaman, Giri and He, Yutong and Akata, Zeynep and Jaakkola, Tommi and Boffi, Nicholas Matthew and Simchowitz, Max},
  journal={arXiv preprint arXiv:2602.05993},
  year={2026}
}

@misc{dieleman2026flowmaps,
  author = {Dieleman, Sander},
  title = {Learning the integral of a diffusion model},
  url = {https://sander.ai/2026/05/06/flow-maps.html},
  year = {2026}
}

@inproceedings{black2024training,
  title={Training diffusion models with reinforcement learning},
  author={Black, Kevin and Janner, Michael and Du, Yilun and Kostrikov, Ilya and Levine, Sergey},
  booktitle={International Conference on Learning Representations},
  volume={2024},
  pages={4965--4987},
  year={2024}
}

@article{fan2023dpok,
  title={Dpok: Reinforcement learning for fine-tuning text-to-image diffusion models},
  author={Fan, Ying and Watkins, Olivia and Du, Yuqing and Liu, Hao and Ryu, Moonkyung and Boutilier, Craig and Abbeel, Pieter and Ghavamzadeh, Mohammad and Lee, Kangwook and Lee, Kimin},
  journal={Advances in neural information processing systems},
  volume={36},
  pages={79858--79885},
  year={2023}
}

@article{shao2024deepseekmath,
  title={Deepseekmath: Pushing the limits of mathematical reasoning in open language models},
  author={Shao, Zhihong and Wang, Peiyi and Zhu, Qihao and Xu, Runxin and Song, Junxiao and Bi, Xiao and Zhang, Haowei and Zhang, Mingchuan and Li, YK and Wu, Yang and others},
  journal={arXiv preprint arXiv:2402.03300},
  year={2024}
}

@article{liu2026flow,
  title={Flow-grpo: Training flow matching models via online rl},
  author={Liu, Jie and Liu, Gongye and Liang, Jiajun and Li, Yangguang and Liu, Jiaheng and Wang, Xintao and Wan, Pengfei and Zhang, Di and Ouyang, Wanli},
  journal={Advances in neural information processing systems},
  volume={38},
  pages={40783--40818},
  year={2026}
}

@inproceedings{he2026tempflow,
  title={Tempflow-grpo: When timing matters for grpo in flow models},
  author={He, Xiaoxuan and Fu, Siming and Zhao, Yuke and Li, Wanli and Yang, Jian and Yin, Dacheng and Rao, Fengyun and Zhang, Bo},
  booktitle={International Conference on Learning Representations},
  volume={2026},
  pages={132869--132895},
  year={2026}
}

@article{savani2026stepwise,
  title={Stepwise Credit Assignment for GRPO on Flow-Matching Models},
  author={Savani, Yash and Kveton, Branislav and Liu, Yuchen and Wang, Yilin and Shi, Jing and Mukherjee, Subhojyoti and Vlassis, Nikos and Singh, Krishna Kumar},
  journal={arXiv preprint arXiv:2603.28718},
  year={2026}
}

@article{lee2023aligning,
  title={Aligning text-to-image models using human feedback},
  author={Lee, Kimin and Liu, Hao and Ryu, Moonkyung and Watkins, Olivia and Du, Yuqing and Boutilier, Craig and Abbeel, Pieter and Ghavamzadeh, Mohammad and Gu, Shixiang Shane},
  journal={arXiv preprint arXiv:2302.12192},
  year={2023}
}

@article{xu2023imagereward,
  title={Imagereward: Learning and evaluating human preferences for text-to-image generation},
  author={Xu, Jiazheng and Liu, Xiao and Wu, Yuchen and Tong, Yuxuan and Li, Qinkai and Ding, Ming and Tang, Jie and Dong, Yuxiao},
  journal={Advances in Neural Information Processing Systems},
  volume={36},
  pages={15903--15935},
  year={2023}
}

@inproceedings{clark2024directly,
  title={Directly fine-tuning diffusion models on differentiable rewards},
  author={Clark, Kevin and Vicol, Paul and Swersky, Kevin and Fleet, David},
  booktitle={International Conference on Learning Representations},
  volume={2024},
  pages={4793--4822},
  year={2024}
}

@article{prabhudesai2023aligning,
  title={Aligning text-to-image diffusion models with reward backpropagation},
  author={Prabhudesai, Mihir and Goyal, Anirudh and Pathak, Deepak and Fragkiadaki, Katerina}
}

@article{uehara2024understanding,
  title={Understanding reinforcement learning-based fine-tuning of diffusion models: A tutorial and review},
  author={Uehara, Masatoshi and Zhao, Yulai and Biancalani, Tommaso and Levine, Sergey},
  journal={arXiv preprint arXiv:2407.13734},
  year={2024}
}

@article{xue2025dancegrpo,
  title={Dancegrpo: Unleashing grpo on visual generation},
  author={Xue, Zeyue and Wu, Jie and Gao, Yu and Kong, Fangyuan and Zhu, Lingting and Chen, Mengzhao and Liu, Zhiheng and Liu, Wei and Guo, Qiushan and Huang, Weilin and others},
  journal={arXiv preprint arXiv:2505.07818},
  year={2025}
}

@inproceedings{zheng2026diffusionnft,
  title={Diffusionnft: Online diffusion reinforcement with forward process},
  author={Zheng, Kaiwen and Chen, Huayu and Ye, Haotian and Wang, Haoxiang and Zhang, Qinsheng and Jiang, Kai and Su, Hang and Ermon, Stefano and Zhu, Jun and Liu, Ming-Yu},
  booktitle={International Conference on Learning Representations},
  volume={2026},
  pages={134129--134150},
  year={2026}
}

@inproceedings{li2026mixgrpo,
  title={Mixgrpo: Unlocking flow-based grpo efficiency with mixed ode-sde},
  author={Li, Junzhe and Cui, Yutao and Huang, Tao and Kong, Weijie and Zeng, Chuxuan and Ma, Yinping and Fan, Chun and Yang, Miles and Zhong, Zhao and Bo, Liefeng},
  booktitle={European Conference on Computer Vision},
  pages={231--248},
  year={2026},
  organization={Springer}
}

@inproceedings{liang2025aesthetic,
  title={Aesthetic post-training diffusion models from generic preferences with step-by-step preference optimization},
  author={Liang, Zhanhao and Yuan, Yuhui and Gu, Shuyang and Chen, Bohan and Hang, Tiankai and Cheng, Mingxi and Li, Ji and Zheng, Liang},
  booktitle={2025 IEEE/CVF Conference on Computer Vision and Pattern Recognition (CVPR)},
  pages={13199--13208},
  year={2025},
  organization={IEEE}
}

@article{zhang2026diffusion,
  title={Diffusion model as a noise-aware latent reward model for step-level preference optimization},
  author={Zhang, Tao and Da, Cheng and Ding, Kun and Yang, Huan and Li, Yan and Gao, Tingting and Zhang, Di and Xiang, Shiming and Pan, Chunhong and others},
  journal={Advances in Neural Information Processing Systems},
  volume={38},
  pages={106202--106235},
  year={2026}
}

@misc{jin2026consis,
  title={Consis-GCPO: Consistency-preserving group causal preference optimization for vision customization},
  author={Jin, Qiaoqiao and She, Dong and Fu, Siming and Wang, Hualiang and Jiang, Jidong},
  year={2026},
  publisher={ICLR}
}

@article{chen2026recast,
  title={ReCAST: Reward Credit Assignment across Timesteps for Online Diffusion Reinforcement},
  author={Chen, Yihang and Ban, Yuanhao and Kao, Kuei-Chun and Hsieh, Cho-Jui},
  journal={arXiv preprint arXiv:2609.13425},
  year={2026}
}

@article{huang2026guide,
  title={How to guide your flow: Few-step alignment via flow map reward guidance},
  author={Huang, Jerry Y and Lin, Justin and Shah, Sheel and Nair, Kartik and Boffi, Nicholas M},
  journal={arXiv preprint arXiv:2604.27147},
  year={2026}
}

@article{potaptchik2026meta,
  title={Meta flow maps enable scalable reward alignment},
  author={Potaptchik, Peter and Saravanan, Adhi and Mammadov, Abbas and Prat, Alvaro and Albergo, Michael S and Teh, Yee Whye},
  journal={arXiv preprint arXiv:2601.14430},
  year={2026}
}

@article{mammadov2026wtf,
  title={WTF?! Simulation-Free Reinforcement Learning with Wasserstein-Tilted Flow Maps},
  author={Mammadov, Abbas and Huang, Jerry Y and Lin, Justin and Kaushik, Partha and Shah, Sheel and Nair, Kartik and Teh, Yee Whye and Boffi, Nicholas M},
  journal={arXiv preprint arXiv:2609.27033},
  year={2026}
}

@misc{flux2024,
    author={Black Forest Labs},
    title={FLUX},
    year={2024},
    howpublished={\url{https://github.com/black-forest-labs/flux}},
}

@inproceedings{ma2025hpsv3,
  title={Hpsv3: Towards wide-spectrum human preference score},
  author={Ma, Yuhang and Wu, Xiaoshi and Sun, Keqiang and Li, Hongsheng},
  booktitle={2025 IEEE/CVF International Conference on Computer Vision (ICCV)},
  pages={15086--15095},
  year={2025},
  organization={IEEE}
}

@article{wu2023human,
  title={Human preference score v2: A solid benchmark for evaluating human preferences of text-to-image synthesis},
  author={Wu, Xiaoshi and Hao, Yiming and Sun, Keqiang and Chen, Yixiong and Zhu, Feng and Zhao, Rui and Li, Hongsheng},
  journal={arXiv preprint arXiv:2306.09341},
  year={2023}
}

@article{kirstain2023pick,
  title={Pick-a-pic: An open dataset of user preferences for text-to-image generation},
  author={Kirstain, Yuval and Polyak, Adam and Singer, Uriel and Matiana, Shahbuland and Penna, Joe and Levy, Omer},
  journal={Advances in neural information processing systems},
  volume={36},
  pages={36652--36663},
  year={2023}
}

@article{schuhmann2022laion,
  title={Laion-5b: An open large-scale dataset for training next generation image-text models},
  author={Schuhmann, Christoph and Beaumont, Romain and Vencu, Richard and Gordon, Cade and Wightman, Ross and Cherti, Mehdi and Coombes, Theo and Katta, Aarush and Mullis, Clayton and Wortsman, Mitchell and others},
  journal={Advances in neural information processing systems},
  volume={35},
  pages={25278--25294},
  year={2022}
}

@inproceedings{silver2014deterministic,
  title={Deterministic policy gradient algorithms},
  author={Silver, David and Lever, Guy and Heess, Nicolas and Degris, Thomas and Wierstra, Daan and Riedmiller, Martin},
  booktitle={International conference on machine learning},
  pages={387--395},
  year={2014},
  organization={Pmlr}
}

@article{lillicrap2015continuous,
  title={Continuous control with deep reinforcement learning},
  author={Lillicrap, Timothy P and Hunt, Jonathan J and Pritzel, Alexander and Heess, Nicolas and Erez, Tom and Tassa, Yuval and Silver, David and Wierstra, Daan},
  journal={arXiv preprint arXiv:1509.02971},
  year={2015}
}

@article{nesterov2017random,
  title={Random gradient-free minimization of convex functions},
  author={Nesterov, Yurii and Spokoiny, Vladimir},
  journal={Foundations of Computational Mathematics},
  volume={17},
  number={2},
  pages={527--566},
  year={2017},
  publisher={Springer}
}

@article{kumar2020zeroth,
  title={Zeroth-order deterministic policy gradient},
  author={Kumar, Harshat and Kalogerias, Dionysios S and Pappas, George J and Ribeiro, Alejandro},
  journal={arXiv preprint arXiv:2006.07314},
  year={2020}
}

@article{saglam2024compatible,
  title={Compatible gradient approximations for actor-critic algorithms},
  author={Saglam, Baturay and Kalogerias, Dionysis},
  journal={arXiv preprint arXiv:2409.01477},
  year={2024}
}

@article{wan2026diffusionart,
  title={DiffusionART: Efficient, stable and scalable reinforcement of diffusion models},
  author={Wan, Zhenglin and Chen, Jiayu and Zhang, Zhengfeiyang and Zhou, Pengfei and Zhao, Wangbo and Kong, Fangyuan and Wan, Pengfei and Gai, Kun and You, Yang},
  journal={arXiv preprint arXiv:2610.12572},
  year={2026}
}

@article{choi2026scaling,
  title={Scaling reinforcement learning for diffusion models via velocity matching},
  author={Choi, Jaemoo and Guo, Wei and Zhu, Yuchen and Vahdat, Arash and Tao, Molei and Berner, Julius and Chen, Yongxin},
  journal={arXiv preprint arXiv:2608.23664},
  year={2026}
}

@article{bergmeister2026reinforce,
  title={Reinforce Adjoint Matching: Scaling RL Post-Training of Diffusion and Flow-Matching Models},
  author={Bergmeister, Andreas and Jegelka, Stefanie and N{\"u}sken, Nikolas and Domingo-Enrich, Carles and Pidstrigach, Jakiw},
  journal={arXiv preprint arXiv:2605.10759},
  year={2026}
}

@article{wan2026supercharging,
  title={Supercharging Visual Generation: Observations, Insights, and Recipes for Scaling Diffusion Reinforcement Learning},
  author={Wan, Zhenglin and Chen, Jiayu and Mao, Weijia and Zhou, Pengfei and Zhao, Wangbo and Kong, Fangyuan and Wan, Pengfei and Gai, Kun and You, Yang},
  journal={arXiv preprint arXiv:2612.26994},
  year={2026}
}
\bibliographystyle{icml2027}

\appendix
\onecolumn

\section{Theoretical Proofs and Extensions}
\label{app:fmpi-final-proofs}

\subsection{Bellman Backups and Flow Map Distillation}
\label{app:fmpi-final-flowmap}

Consider taking an arbitrary action $x_{t_{k+1}}$ at state $s_k$, which deterministically transitions to $s_{k+1}$, and following the target policy $\pi$ thereafter. Since intermediate rewards vanish ($r_j = 0$ for $j < K - 1$) and $r_{K-1} = R(x_0)$, we have
\begin{equation}
 Q^\pi(s_k,x_{t_{k+1}})
 =\mathbb E_\pi\!\left[\sum_{j=k}^{K-1}r_j\,\middle|\,s_k,x_{t_{k+1}}\right]
  =\mathbb E_\pi\!\left[R(x_0)\mid s_k,x_{t_{k+1}}\right]
  =\mathbb E_\pi\!\left[R(x_0)\mid s_{k+1}\right].
\end{equation}
When the target policy is the deterministic ODE policy $\mu_\theta$, the terminal state is uniquely given by $x_0 = F_\theta(x_{t_{k+1}}, t_{k+1}, 0)$. Hence, the conditional distribution of $x_0$ given $s_{k+1}$ collapses to the Dirac delta $\delta_{F_\theta(x_{t_{k+1}}, t_{k+1}, 0)}$, and in the notation of \cref{eq:bellman-pullback},
\begin{equation}
 Q^{\mu_\theta}(s_k,x_{t_{k+1}})=\int_{\mathbb R^d}R(z)\,\delta_{F_\theta(x_{t_{k+1}},t_{k+1},0)}(\mathrm dz)
  =R(F_\theta(x_{t_{k+1}},t_{k+1},0)).
\end{equation}
Replacing the exact endpoint by its prediction defines \cref{eq:q-surrogate}:
\begin{equation}
Q_\phi(s_k,x_{t_{k+1}})=R(F_\phi(x_{t_{k+1}},t_{k+1},0)).
\end{equation}
 
At $k=K-1$, $F_\phi(x_0,0,0)=x_0+(0-0)u_\phi(x_0,0,0)=x_0$, so the boundary value is exactly $R(x_0)$.
For $k<K-1$, $s_{k+1}=(x_{t_{k+1}},t_{k+1},c)$ is already determined. Conditioning on the next action gives
\begin{equation}
\begin{aligned}
 Q^\pi(s_k,x_{t_{k+1}})
 &=r_k+\mathbb E_\pi\![
   \mathbb E_\pi[\sum_{j=k+1}^{K-1}r_j\,|\,s_{k+1},x_{t_{k+2}}]
   \,|\,s_k,x_{t_{k+1}}]\\
 &=r_k+\mathbb E_\pi\!\left[
       Q^\pi(s_{k+1},x_{t_{k+2}})\mid s_k,x_{t_{k+1}}\right]\\
 &=r_k+\int Q^\pi(s_{k+1},z)\,\pi(\mathrm dz\mid s_{k+1})\\
 &=r_k+Q^\pi(s_{k+1},\mu_\theta^{\mathrm{ODE}}(s_{k+1}))\\
 &=Q^\pi(s_{k+1},\mu_\theta^{\mathrm{ODE}}(s_{k+1}))
\end{aligned}
\end{equation}
Using $Q_\phi$ on both sides and detaching the target yields the TD update:
\begin{equation}
 Q_\phi(s_k,x_{t_{k+1}})\ \leftarrow\
\operatorname{sg}\!\left(Q_\phi(s_{k+1},\mu_\theta^{\mathrm{ODE}}(s_{k+1}))\right).
\end{equation}

 Dropping $R$ therefore yields the reward-free teacher-step flow-map consistency update:
\begin{equation}
  F_\phi(x_{t_{k+1}}, t_{k+1}, 0)
  \;\leftarrow\;
  \operatorname{sg}\!\left(F_\phi\!\left(\mu_\theta^{\mathrm{ODE}}(s_{k+1}),\, t_{k+2},\, 0\right)\right).
\end{equation}

This update directly discretizes flow map self-consistency via a one step Euler teacher; as established by Theorem~1 of \citet{song2023consistency}, driving this consistency error to zero recovers the ODE flow map up to standard discretization error.

\subsection{Zeroth-Order Deterministic Policy Gradient}
\label{app:fmpi-final-center}

\paragraph{Proof of \cref{lem:zdpg} (Zeroth-Order Gradient Estimate).}
\label{app:zdpg}
Fix $s_k \in \mathcal{S}$ and $\sigma_k > 0$. By definition of the Gaussian-smoothed critic $\widetilde{Q}_\phi(s_k, x) = \mathbb{E}_{\varepsilon_k \sim \mathcal{N}(0, I_d)}[Q_\phi(s_k, x + \sigma_k \varepsilon_k)]$, substituting $y = x + \sigma_k u$ ($\mathrm{d}u = \sigma_k^{-d}\mathrm{d}y$) yields
\begin{equation}
\begin{aligned}
  \widetilde{Q}_\phi(s_k, x)
  &= \frac{1}{(2\pi)^{d/2}} \int_{\mathbb{R}^d} Q_\phi(s_k, x + \sigma_k u)\, \exp\!\left(-\frac{\|u\|^2}{2}\right)\mathrm{d}u \\
  &= \frac{1}{(2\pi \sigma_k^2)^{d/2}} \int_{\mathbb{R}^d} Q_\phi(s_k, y)\, \exp\!\left(-\frac{\|y - x\|^2}{2\sigma_k^2}\right)\mathrm{d}y.
\end{aligned}
\end{equation}
Since $\mathbb{E}_{\varepsilon_k}[Q_\phi(s_k, x + \sigma_k \varepsilon_k)^2] < \infty$, Cauchy--Schwarz with the rapid decay of the Gaussian kernel justifies differentiating under the integral sign with respect to $x$:
\begin{equation}
\begin{aligned}
  \nabla_x \widetilde{Q}_\phi(s_k, x)
  &= \frac{1}{(2\pi \sigma_k^2)^{d/2}} \int_{\mathbb{R}^d} Q_\phi(s_k, y)\,\frac{y - x}{\sigma_k^2}\,\exp\!\left(-\frac{\|y - x\|^2}{2\sigma_k^2}\right)\mathrm{d}y \\
  &= \mathbb{E}_{\varepsilon_k}\!\left[\frac{Q_\phi(s_k, x + \sigma_k \varepsilon_k)}{\sigma_k}\,\varepsilon_k\right].
\end{aligned}
\end{equation}
Because $\varepsilon_k \sim \mathcal{N}(0, I_d)$ is symmetric around the origin, replacing $\varepsilon_k$ by $-\varepsilon_k$ gives
\begin{equation}
  \nabla_x \widetilde{Q}_\phi(s_k, x)
  = -\mathbb{E}_{\varepsilon_k}\!\left[\frac{Q_\phi(s_k, x - \sigma_k \varepsilon_k)}{\sigma_k}\,\varepsilon_k\right].
\end{equation}
Averaging the two identities yields the symmetric two-point estimator:
\begin{equation}
  \nabla_x \widetilde{Q}_\phi(s_k, x)
  = \mathbb{E}_{\varepsilon_k}\!\left[\frac{Q_\phi(s_k, x^+) - Q_\phi(s_k, x^-)}{2\sigma_k}\,\varepsilon_k\right],
  \label{zdpg}
\end{equation}

where $x^\pm = x \pm \sigma_k \varepsilon_k$. When $\nabla_x Q_\phi(s_k, \cdot)$ is $L$-Lipschitz, this Gaussian smoothing introduces a first-order bias relative to the exact critic gradient \citep{kumar2020zeroth}:
\begin{equation}
  \big\|\nabla_x \widetilde{Q}_\phi(s_k, x) - \nabla_x Q_\phi(s_k, x)\big\|
  = \big\|\mathbb{E}_{\varepsilon_k}[\nabla_x Q_\phi(s_k, x + \sigma_k\varepsilon_k) - \nabla_x Q_\phi(s_k, x)]\big\|
  \le L\sigma_k\,\mathbb{E}_{\varepsilon_k}[\|\varepsilon_k\|]
  \le L\sigma_k\sqrt{d} = O(\sigma_k).
  \label{error-lip}
\end{equation}

\paragraph{From Displacement to Gradient Error.}
\label{app:zdpg-err}
Ideally, the smoothed deterministic policy gradient evaluates the critic gradient at the ODE action $x = \mu_\theta^{\mathrm{ODE}}(s_k)$, whereas our SDE rollout centers the two-point probes at the SDE mean $x = \mu_\theta(s_k)$. 
Subtract the deterministic Euler step from (13):
\begin{equation}
\begin{aligned}
 \Delta_k&:=\mu_\theta(s_k)-\mu_\theta^{\mathrm{ODE}}(s_k)\\
 &=x_{t_k}-h_k\!\left[v_\theta(x_{t_k},t_k,c)+\frac{\beta_k^2}{2t_k}\hat x_1(x_{t_k},t_k)\right]
   -[x_{t_k}-h_kv_\theta(x_{t_k},t_k,c)]\\
 &=-\frac{h_k\beta_k^2}{2t_k}\hat x_1(x_{t_k},t_k)
  =-\frac{\sigma_k^2}{2t_k}\hat x_1(x_{t_k},t_k).
\end{aligned}
\end{equation}

Under the same $L$-Lipschitz condition on $\nabla_x Q_\phi(s_k, \cdot)$, $\nabla_x \widetilde{Q}_\phi(s_k, \cdot)$ is also $L$-Lipschitz, so evaluating at $\mu_\theta(s_k)$ instead of $\mu_\theta^{\mathrm{ODE}}(s_k)$ yields
\begin{equation}
  \big\|\nabla_x \widetilde{Q}_\phi(s_k, \mu_\theta(s_k)) - \nabla_x \widetilde{Q}_\phi(s_k, \mu_\theta^{\mathrm{ODE}}(s_k))\big\|
  \le L\|\Delta_k\|
  = \frac{\sigma_k^2 L}{2t_k}\,\big\|\hat{x}_1(x_{t_k}, t_k)\big\|.
\end{equation}
which is of second order $O(\sigma_k^2)$---strictly higher order than the intrinsic $O(\sigma_k)$ smoothing error above\cref{error-lip}.

\subsection{Deterministic and Stochastic Policy Gradients}
\label{app:fmpi-final-theorem43}

\paragraph{Jacobian and Gaussian score function.}
We define $v = v_\theta(x_{t_k}, t_k, c)$ for simple. Substituting $\hat{x}_1(x_{t_k}, t_k) = x_{t_k} + (1 - t_k)v$ into \cref{eq:sde-step} relates the deterministic ODE step and the SDE mean via
\begin{equation}
\begin{aligned}
  \mu_\theta^{\mathrm{ODE}}(s_k) &= x_{t_k} - h_k v, \\
  \mu^\mathrm{SDE}_\theta(s_k)
  = x_{t_k} - h_k v - \frac{h_k\beta_k^2}{2t_k}\big[x_{t_k} + (1 - t_k)v\big]
   &= \left(1 - \frac{h_k\beta_k^2}{2t_k}\right)x_{t_k} - h_k\underbrace{\left(1 + \frac{\beta_k^2(1 - t_k)}{2t_k}\right)}_{\kappa_k > 0} v.
\end{aligned}
\end{equation}
Differentiating with respect to $\theta$ at fixed $s_k$ gives
\begin{equation}
  J_\theta(\mu^\mathrm{SDE}_\theta(s_k))  = \kappa_k J_\theta(\mu_\theta^{\mathrm{ODE}}(s_k)).
\end{equation}
For the Gaussian transition $\pi_\theta(z \mid s_k) = \mathcal{N}(z;\, \mu^\mathrm{SDE}_\theta(s_k), \sigma_k^2 I_d)$, differentiating the log-density $\log\pi_\theta(z \mid s_k) = -\frac{1}{2\sigma_k^2}\|z - \mu^\mathrm{SDE}_\theta(s_k)\|^2 + \mathrm{const}$ yields
\begin{equation}
  \nabla_\theta \log \pi_\theta(z \mid s_k) = \frac{1}{\sigma_k^2}\,J_\theta(\mu^\mathrm{SDE}_\theta(s_k))^\top \big(z - \mu^\mathrm{SDE}_\theta(s_k)\big).
\end{equation}
Evaluating at the sampled transition $x_{t_{k+1}}^+ = \mu_\theta(s_k) + \sigma_k\varepsilon_k$ and applying the Jacobian relation above gives
\begin{equation}
  \nabla_\theta \log \pi_\theta(x_{t_{k+1}}^+ \mid s_k)
  = \frac{1}{\sigma_k}\,J_\theta(\mu^\mathrm{SDE}_\theta(s_k))^\top \varepsilon_k
  = \frac{\kappa_k}{\sigma_k}\,J_\theta(\mu_\theta^{\mathrm{ODE}}(s_k))^\top \varepsilon_k.
\end{equation}

\paragraph{Policy Gradient Reformulation.}
Evaluating \cref{zdpg} at $x = \mu_\theta(s_k)$, we have:
\begin{equation}
\begin{aligned}
  \widehat{g}_k^{\,\mathrm{ODE}}
  &= J_\theta(\mu_\theta^{\mathrm{ODE}}(s_k))^\top \nabla_x \widetilde{Q}_\phi(s_k, \mu_\theta(s_k)) \\
  &= J_\theta(\mu_\theta^{\mathrm{ODE}}(s_k))^\top \mathbb{E}_{\varepsilon_k}\![\frac{Q_\phi(s_k, x_{t_{k+1}}^+) - Q_\phi(s_k, x_{t_{k+1}}^-)}{2\sigma_k}\,\varepsilon_k] \\
  &= \frac{1}{\kappa_k}\,\mathbb{E}_{\varepsilon_k}\![\frac{Q_\phi(s_k, x_{t_{k+1}}^+) - Q_\phi(s_k, x_{t_{k+1}}^-)}{2}\,\nabla_\theta \log \pi_\theta(x_{t_{k+1}}^+ \mid s_k)] \\
  &= \frac{1}{\kappa_k}\,\mathbb{E}_{\varepsilon_k}\![A_k^{\mathrm{sym}}(s_k, \varepsilon_k)\,\nabla_\theta \log \pi_\theta(x_{t_{k+1}}^+ \mid s_k)],
\end{aligned}
\end{equation}
which recovers \cref{eq:ode-dpg} with the symmetric per-state credit $A_k^{\mathrm{sym}}(s_k, \varepsilon_k) = \frac{1}{2}[Q_\phi(s_k, x_{t_{k+1}}^+) - Q_\phi(s_k, x_{t_{k+1}}^-)]$ in \cref{eq:sym-adv}. Finally, because $\varepsilon_k \sim \mathcal{N}(0, I_d)$ is symmetric around zero,  so $\mathbb{E}_{\varepsilon_k}[Q_\phi(s_k, x_{t_{k+1}}^+)] = \mathbb{E}_{\varepsilon_k}[Q_\phi(s_k, x_{t_{k+1}}^-)]$ and hence $\mathbb{E}_{\varepsilon_k}[A_k^{\mathrm{sym}}(s_k, \varepsilon_k)] = 0$.
In practice, under the Flow-GRPO noise schedule $\beta_k = \eta \sqrt{t_k / (1 - t_k)}$ \citep{liu2026flow}, $\kappa_k = 1 + \eta^2 / 2$ is constant for all $k \ge 1$ (with $\kappa_0 = 1$), so we omit $1/\kappa_k$ and plug $A_k^{\mathrm{sym}}$ directly into the proximal objective \cref{eq:ppo-obj}.

\section{Experimental Setup and Additional Experimental }
\label{app:exp-details}

\paragraph{Training and Evaluation Prompt Datasets.}
All experiments use the HPDv2 benchmark \citep{wu2023human}, adopting the training prompt split directly from the official TempFlow-GRPO\citep{he2026tempflow}. In-domain evaluation uses all $400$ official HPDv2 test prompts, and out-of-distribution (OOD) generalization in \cref{tab:main} is evaluated zero-shot on $400$ held-out prompts from Pick-a-Pic \citep{kirstain2023pick}.

\paragraph{Reward Models.}
\label{app:exp-rewards}
For policy optimization, we use three public preference models: \textbf{HPSv3} \citep{ma2025hpsv3}, a vision-language human preference scorer; \textbf{PickScore} \citep{kirstain2023pick}, a CLIP-ViT-H/14 model trained on Pick-a-Pic comparisons; and \textbf{ImageReward} \citep{xu2023imagereward}, a BLIP-based preference model evaluated with its official $z$-score normalization. To evaluate unseen generalization and detect reward hacking, we additionally track \textbf{HPSv2.1} \citep{wu2023human} and \textbf{LAION Aesthetic Predictor v2} \citep{schuhmann2022laion} as held-out metrics.

\paragraph{Multi-Reward Objective.}
Prior to RL, we measure the pooled within-prompt standard deviation $\sigma_i^{\mathrm{base}}$ of $\tilde{R}_i$ on base FLUX.1-dev samples generated by the $10$-step SDE sampler ($96$ prompt groups $\times 24$ samples), obtaining fixed constants $\sigma_{\mathrm{HPSv3}}^{\mathrm{base}} = 0.1509$, $\sigma_{\mathrm{Pick}}^{\mathrm{base}} = 0.0191$, and $\sigma_{\mathrm{IR}}^{\mathrm{base}} = 0.3885$. All methods optimize the stationary composite objective
\begin{equation}
  R_{\mathrm{multi}}(x_0, c) = \sum_{i=1}^M w_i \, \frac{\tilde{R}_i(x_0, c)}{\sigma_i^{\mathrm{base}}},
  \label{eq:app-multireward}
\end{equation}
with weights $(w_{\mathrm{HPSv3}}, w_{\mathrm{Pick}}) = (0.5, 0.5)$ for two-reward alignment and $(w_{\mathrm{HPSv3}}, w_{\mathrm{Pick}}, w_{\mathrm{IR}}) = (0.5, 0.25, 0.25)$ for three-reward alignment.

\begin{figure}[!htbp]
    \centering
    \includegraphics[width=0.55\linewidth]{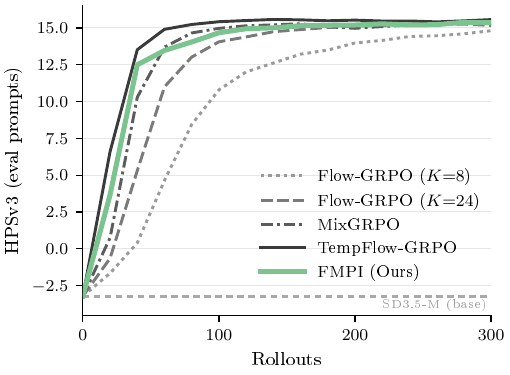}
    \caption{HPSv3 training curves on SD3.5-Medium on evaluation prompts. With a single trajectory per prompt, FMPI converges faster than Flow-GRPO ($K=24$) and matches strong baselines.}
    \label{fig:sd35-hpsv3}
\end{figure}

\begin{figure}[!htbp]
    \centering
    \includegraphics[width=0.82\linewidth]{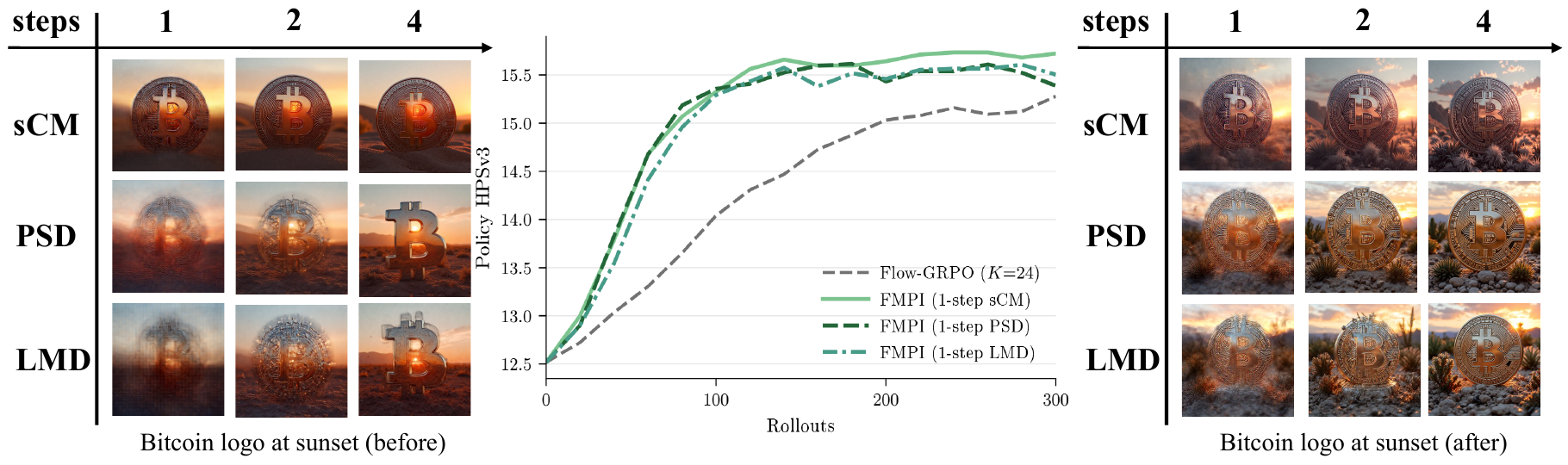}
    \caption{Comparison of three flow-map parameterizations (sCM, PSD, and LMD) as critics for FMPI on FLUX.1-dev. \textbf{Left:} Qualitative $1$-, $2$-, and $4$-step generations from the distilled flow maps. \textbf{Right:} Policy HPSv3 training curves using each map as a $1$-step critic, showing that all three variants outperform Flow-GRPO ($K=24$).}
    \label{fig:flowmap-critics}
\end{figure}

\paragraph{Alignment on SD3.5-Medium.}
To verify cross-backbone generality, we further evaluate FMPI on SD3.5-Medium using HPDv2 dataset with HPSv3 reward in \cref{fig:sd35-hpsv3}. Using only a single trajectory per prompt, FMPI surpasses an HPSv3 score of $15.0$ by rollout $140$---$40$ rollouts earlier than Flow-GRPO.
By rollout $300$, FMPI achieves final performance comparable to MixGRPO and TempFlow-GRPO.
\paragraph{Choice of Flow Maps Distillation Objective.}
\label{threefm}
To test whether FMPI depends on a specific distillation objective, we compare three flow-map families distilled from frozen FLUX.1-dev for $10{,}000$ updates on HPDv3 image--text pairs: \textbf{sCM}, which enforces Eulerian consistency toward the same clean endpoint from nearby states along a teacher trajectory; \textbf{progressive self-distillation (PSD)\cite{boffi2026build}}, which enforces the semigroup property by matching a direct jump to two student jumps through the midpoint; and \textbf{Lagrangian map distillation (LMD)\cite{boffi2024flow}}, which aligns endpoint variations with the teacher velocity as the destination time changes (both PSD and LMD take source time $t$ and destination time $s \le t$). As shown in \cref{fig:flowmap-critics} (left), sCM produces a recognizable Bitcoin emblem in a single step, whereas PSD and LMD require four steps to recover sharp outlines. Nevertheless, when plugged into FMPI as one-step critics (\cref{fig:flowmap-critics}, right), all three variants converge faster than Flow-GRPO ($K=24$) and substantially improve policy HPSv3 over $300$ rollouts---from $12.52$ to $15.72$ (sCM), $15.39$ (PSD), and $15.50$ (LMD).

\paragraph{Source of Clean Latents for Online Flow Maps.}
During online flow map updates, we construct noisy inputs by perturbing a clean latent $x_0$ sourced either from the current policy's rollout endpoint (prompt-only) or from a paired reference image. As shown in \cref{tab:fmpi-x0}, both FLUX.1-dev variants achieve comparable in-domain HPSv3 scores on HPDv2 ($15.533$ vs.\ $15.616$), confirming that FMPI works effectively without paired reference images. When paired references are available, however, they consistently improve generalization on held-out ImageReward ($+0.157$ on HPDv2; $+0.196$ on Pick-a-Pic) as well as OOD Pick-a-Pic HPSv3 ($+0.216$).

\begin{table}[!ht]
\centering
\small
\setlength{\tabcolsep}{10pt}
\caption{FLUX.1-dev policies trained with HPSv3, evaluated at rollout 300 with 20 ODE steps. Each prompt set contains 400 prompts with two samples per prompt.}
\label{tab:fmpi-x0}
\smallskip
\begin{tabular}{@{}lcccc@{}}
\toprule
 & \multicolumn{2}{c}{HPDv2} & \multicolumn{2}{c@{}}{Pick-a-Pic} \\
\cmidrule(lr){2-3} \cmidrule(l){4-5}
Source of $x_0$ & HPSv3 & ImageReward & HPSv3 & ImageReward \\
\midrule
Policy rollout endpoint & 15.533 & 0.972 & 11.575 & 0.784 \\
Reference image  & \textbf{15.616} & \textbf{1.129} & \textbf{11.791} & \textbf{0.980} \\
\bottomrule
\end{tabular}
\end{table}

\begin{figure}[!htbp]
    \centering
    \includegraphics[width=0.55\linewidth]{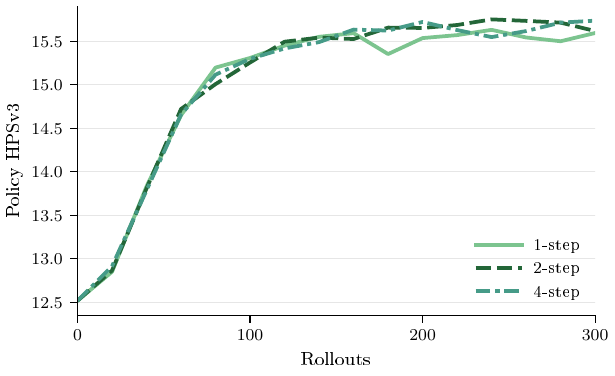}
    \caption{Ablation on the number of flow-map critic evaluation steps ($1$-, $2$-, and $4$-step) during HPSv3 training on FLUX.1-dev. Increasing from $1$ to $2$ steps slightly improves late-stage policy HPSv3, while $4$ steps yields diminishing returns.}
    \label{fig:flowmap-steps}
\end{figure}

\paragraph{Number of Flow Map Critic Steps.}
We ablate the number of flow-map evaluation steps used by the critic during RL training on FLUX.1-dev with HPSv3 \cref{fig:flowmap-steps}, comparing $1$, $2$, and $4$-step critics. All three settings exhibit nearly identical early convergence over the first $100$ rollouts, showing that even a single-step flow map already provides reliable step-level credit. Increasing from $1$-step to $2$-step evaluation yields slightly smoother training dynamics and a modest gain in late-stage HPSv3, whereas further increasing to $4$ steps brings negligible additional improvement over $2$ steps while incurring higher critic evaluation overhead. These results suggest that $1$--$2$ flow-map steps already capture nearly equivalent gradient information for policy updates, whereas additional critic steps yield minimal marginal benefit.

\begin{figure}[!htbp]
    \centering
    \includegraphics[width=0.7\linewidth]{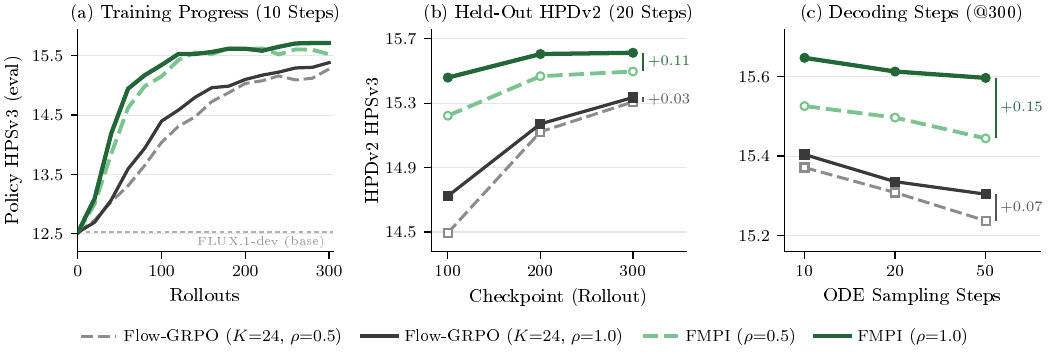}
    \caption{Ablation on the updated denoising step fraction $\rho \in \{0.5, 1.0\}$ on FLUX.1-dev (HPSv3): (a) online training progress, (b) held-out HPDv2 ($20$ ODE steps), and (c) decoding-step generalization at rollout $300$.}
    \label{fig:step-fraction}
\end{figure}

\paragraph{Effect of Updated Denoising Step Fraction $\rho$.}
\cref{fig:step-fraction} compares updating half versus all denoising steps per rollout, $\rho = 0.5$ vs.\ $1.0$, on FLUX.1-dev. While Flow-GRPO benefits little from $\rho = 1.0$ due to sharing one terminal advantage across steps, \ours{} achieves consistent held-out gains across checkpoints and $10$- to $50$-step ODE decoding via distinct step-level credit $A_k^{\mathrm{sym}}$, motivating $\rho = 1.0$ for multi-reward and SD3.5-Medium runs.

\newpage
\section{Additional Visualizations}
\begin{figure}[!htbp]
    \centering
    \includegraphics[width=0.85\linewidth]{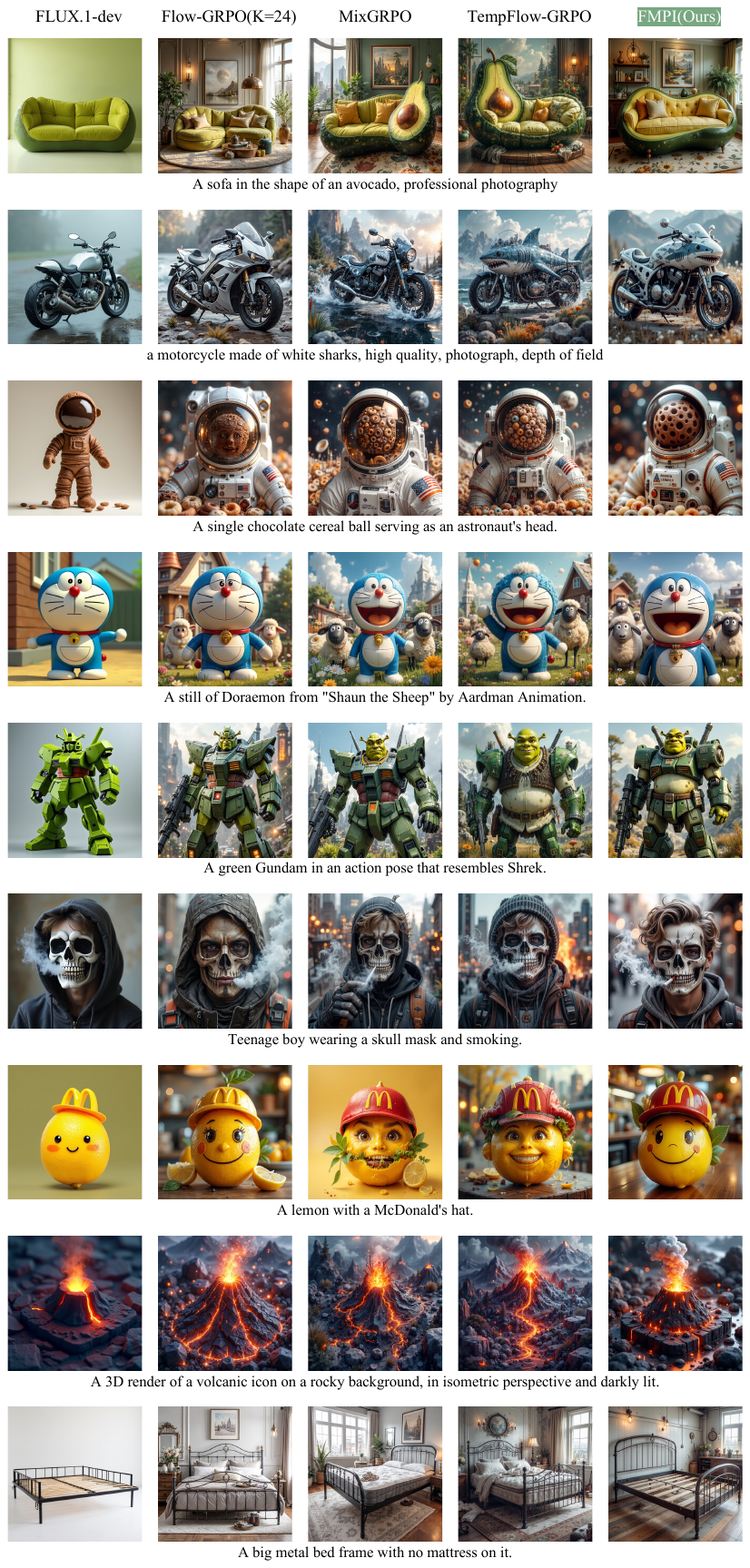}
    \caption{Additional qualitative comparisons on FLUX.1-dev across diverse prompts (Part~1).}
    \label{fig:qual-app-1}
\end{figure}
\begin{figure}
    \centering
    \includegraphics[width=0.85\linewidth]{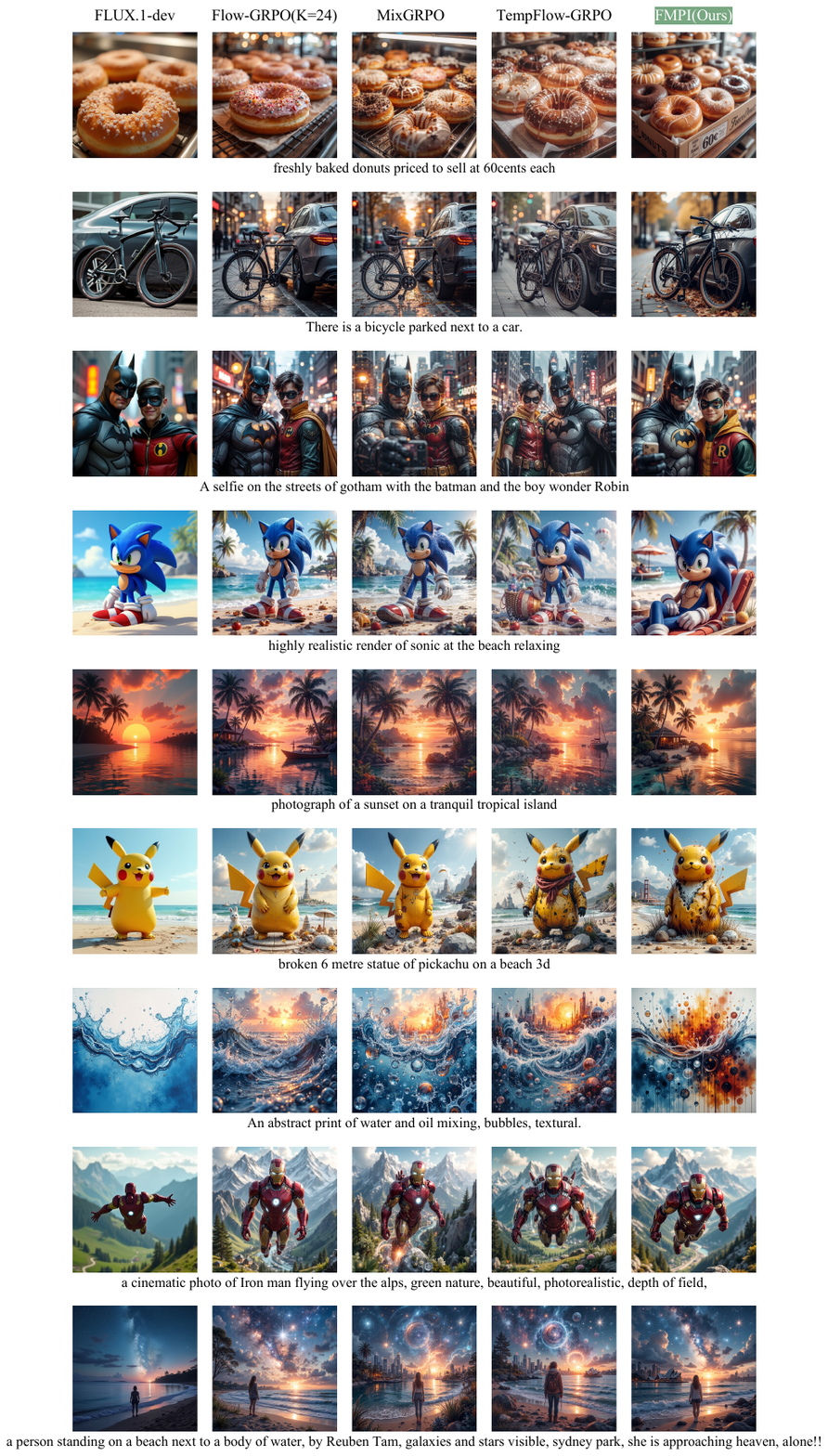}
    \caption{Additional qualitative comparisons on FLUX.1-dev across diverse prompts (Part~2).}
    \label{fig:placeholder}
\end{figure}

\end{document}